\documentclass[11pt]{article}
\usepackage[margin=0.8in]{geometry}
\usepackage{ragged2e}
\usepackage{amsmath,amssymb,amsfonts,mathtools,amsthm,booktabs,microtype}
\usepackage{graphicx}
\usepackage{subcaption}
\usepackage{float}
\usepackage{capt-of}
\usepackage{placeins}
\usepackage{algpseudocode}
\usepackage[dvipsnames,svgnames,x11names,table]{xcolor}
\providecommand{\MakeLinkTarget}[2][]{}
\makeatletter
\RequirePackage{xcolor}
\definecolor{DarkPurple}{RGB}{68,68,89}
\definecolor{LightPurple}{RGB}{126,126,166}
\definecolor{Olive}{RGB}{109,140,100}
\definecolor{DarkerPurple}{RGB}{41,41,89}
\definecolor{lightblue}{RGB}{126,126,166}
\definecolor{lightpurple}{RGB}{126,126,166}

\usepackage[numbers,sort&compress]{natbib}

\definecolor{LinkBlue}{HTML}{2970CC}
\RequirePackage[colorlinks=true,linkcolor=LinkBlue,urlcolor=LinkBlue,citecolor=LinkBlue,breaklinks,backref=page]{hyperref}

\usepackage{backref}

\renewcommand*{\backref}[1]{}
\renewcommand*{\backrefalt}[4]{\ifcase#1\relax\or(page #2)\else(pages #2)\fi}

\RequirePackage{nicematrix}

\RequirePackage[most]{tcolorbox}
\RequirePackage{xparse}
\tcbset{bofflab-common/.style={
  enhanced, breakable,
  boxsep=6pt, left=8pt, right=8pt, top=6pt, bottom=6pt,
  before skip=8pt, after skip=8pt,
  arc=10pt
}}

\tcbset{bofflab-title/.style={
  bofflab-common,
  colback=LightPurple!8,
  boxrule=0pt,
  frame hidden,
  left=0.5cm,right=0.5cm,top=0.30cm,bottom=0.30cm
}}

\RequirePackage{etoolbox}

\newcommand\blab@addtolist[5][]{%
  \begingroup
    \if\relax#3\relax\def\sep{}\else\def\sep{#5}\fi
    \let\protect\@unexpandable@protect
    \xdef#3{\expandafter{#3}\sep #4[#1]{#2}}%
  \endgroup
}

\newcommand\blab@authorlist{}
\newcommand\blab@authorformat[2][]{{\sffamily #2$^{#1}$}}
\renewcommand\author[2][]{\blab@addtolist[#1]{#2}{\blab@authorlist}{\blab@authorformat}{,\;}}

\newcommand\blab@midlist{}
\newcommand\blab@midformat[2][]{{\sffamily #2$^{#1}$}}
\newcommand\midauthor[2][]{\blab@addtolist[#1]{#2}{\blab@midlist}{\blab@midformat}{,\quad}}

\newcommand\blab@seniorlist{}
\newcommand\blab@seniorformat[2][]{{\sffamily #2$^{#1}$}}
\newcommand\seniorauthor[2][]{\blab@addtolist[#1]{#2}{\blab@seniorlist}{\blab@seniorformat}{,\quad}}

\newcommand\blab@affiliationlist{}
\newcommand\blab@affiliationformat[2][]{{\normalsize $^{#1}$#2}}
\newcommand\affiliation[2][]{\blab@addtolist[#1]{#2}{\blab@affiliationlist}{\blab@affiliationformat}{,\quad}}

\newcommand\blab@contributionlist{}
\newcommand\blab@contributionformat[2][]{{\small $^{#1}$#2}}
\newcommand\contribution[2][]{\blab@addtolist[#1]{#2}{\blab@contributionlist}{\blab@contributionformat}{,\;}}

\newcommand*{\blab@abstract}{}
\RenewDocumentEnvironment{abstract}{+b}{\gdef\blab@abstract{#1}}{}

\makeatletter
\renewcommand{\maketitle}{%
  \begin{tcolorbox}[bofflab-title]
    \setlength{\parindent}{0pt}%
    \centering
    {\LARGE\bfseries \@title\par}%
    \vspace{0.5em}%
    {\normalsize \blab@authorlist\par}%
    \ifdefempty{\blab@midlist}{}{%
      \vspace{0.2em}%
      {\normalsize \blab@midlist\par}%
    }%
    \ifdefempty{\blab@seniorlist}{}{%
      \vspace{0.2em}%
      {\normalsize \blab@seniorlist\par}%
    }%
    \vspace{0.4em}%
    {\normalsize \blab@affiliationlist\par}%
    \ifdefempty{\blab@contributionlist}{}{%
      \vspace{0.2em}%
      {\blab@contributionlist\par}%
    }%
    \vspace{0.5em}%
    \ifx\blab@abstract\@empty\else
      \justify
      {\sffamily\bfseries Abstract.}\quad\blab@abstract\par
    \fi
  \end{tcolorbox}%
}
\makeatother

\RequirePackage{titlesec}
\titleformat*{\section}{\Large\sffamily\bfseries}
\titleformat*{\subsection}{\large\sffamily\bfseries}
\titleformat*{\subsubsection}{\normalsize\sffamily\bfseries}

\newtcolorbox{resultbox}[1][]{
  bofflab-common,
  colback=LightPurple!8,
  colframe=DarkerPurple!35,
  boxrule=0.6pt,
  coltitle=DarkerPurple,
  fonttitle=\bfseries,
  title=Result,
  #1
}

\newtcolorbox{notebox}[1][]{
  bofflab-common,
  colback=Olive!8,
  colframe=Olive!50!black,
  boxrule=0.6pt,
  coltitle=black,
  fonttitle=\bfseries,
  title=Note,
  #1
}

\definecolor{keylavender}{RGB}{245,245,250}
\newtcolorbox{lavenderbox}{
  bofflab-common,
  colback=keylavender,
  colframe=keylavender,
  boxrule=0pt,
  arc=3pt,
  left=8pt, right=8pt, top=6pt, bottom=6pt
}

\makeatletter
\patchcmd\NAT@citexnum{\let\NAT@last@num\NAT@num}{\MakeLinkTarget[cite]{}\Hy@backout{\@citeb\@extra@b@citeb}\let\NAT@last@num\NAT@num}{}{\fail}
\makeatother

\makeatother
\setcitestyle{numbers,square,citesep={,}}
\usepackage{url}
\usepackage{afterpage}
\usepackage{caption}
\usepackage{parskip}
\newcommand{\R}{\mathbb{R}}
\newcommand{\E}{\mathbb{E}}
\newcommand{\law}{\mathop{\mathrm{Law}}}

\newcommand{\sg}{\operatorname{sg}}

\DeclarePairedDelimiter{\norm}{\lVert}{\rVert}

\DeclareMathOperator*{\argmin}{arg\,min}
\newif\ifshownotes
\shownotestrue

\newcommand{\jl}[1]{}
\providecommand{\ADD}[1]{#1}
\providecommand{\DEL}[1]{}
\definecolor{MovedYellow}{RGB}{204,153,0}
\definecolor{MovedPurple}{RGB}{148,0,211}
\usepackage[normalem]{ulem}
\providecommand{\apadd}[1]{#1}
\providecommand{\apremove}[1]{}

\providecommand{\MOVTO}[1]{}
\newcommand{\martin}[1]{}

\usepackage{thmtools,thm-restate}
\usepackage{enumitem}
\makeatletter
\def\thm@space@setup{%
  \thm@preskip=0.8em plus 0.2em minus 0.2em
  \thm@postskip=0.8em plus 0.2em minus 0.2em
}
\makeatother
\newtheorem{theorem}{Theorem}[section]
\newtheorem*{transportrestatement}{Theorem~\ref*{thm:endpoint}}
\newtheorem{proposition}[theorem]{Proposition}
\newtheorem{lemma}[theorem]{Lemma}
\newtheorem{definition}[theorem]{Definition}

\newtheorem{assumption}{Assumption}
\newcounter{algorithm}
\makeatletter
\providecommand{\theHALG@line}{\thealgorithm.\arabic{ALG@line}}
\makeatother

\usepackage[capitalise,noabbrev]{cleveref}
\title{Equilibrium Flow Maps}

\author[\ast]{Justin Lin}
\author[\ast]{Martin Drieux}
\author[\ast]{Jerry Y.\ Huang}
\author{Sanjit Dandapanthula}
\seniorauthor{Nicholas M.\ Boffi}
\affiliation{Carnegie Mellon University}
\contribution[\ast]{Equal contribution}

\begin{document}
\begin{abstract}
Equilibrium-based generative models such as Equilibrium Matching learn a time-independent vector field whose equilibrium points describe the data distribution.
Because these dynamics evolve over an infinite time horizon, the model's output can be iteratively refined by integrating over a longer horizon, providing a way to expend additional computation at inference.
Despite this advantage, sampling still requires many network evaluations to integrate the field.
To address this challenge, we introduce \emph{Equilibrium Flow Maps} (EqFM), which learn the solution operator of this autonomous flow directly.
For a time-independent field, we show that the flow map depends only on a single time denoting the duration of integration, rather than separate start and end times as in the standard formulation of flow maps.
To learn an equilibrium flow map, we construct the corresponding autonomous flow through an infinite-horizon stochastic interpolant.
We show that its infinite horizon can be compactified onto a bounded interval, which enables us to define a single flow map that predicts both short refinement steps and the direct jump to equilibrium.
We derive Lagrangian, Eulerian, and semigroup characterizations of this map, and show that each yields objectives for direct training and for distillation from an autonomous teacher.
Through numerical experiments on ImageNet-256, we show that EqFM improves from FID $2.90$ at 1 NFE to $1.96$ at 8 NFE, within $0.1$ of equilibrium-based models that integrate their field with 500 NFE.
\end{abstract}

\maketitle

\begin{figure}[H]
  \centering
  \newsavebox{\efmschem}\sbox{\efmschem}{\includegraphics[height=4cm]{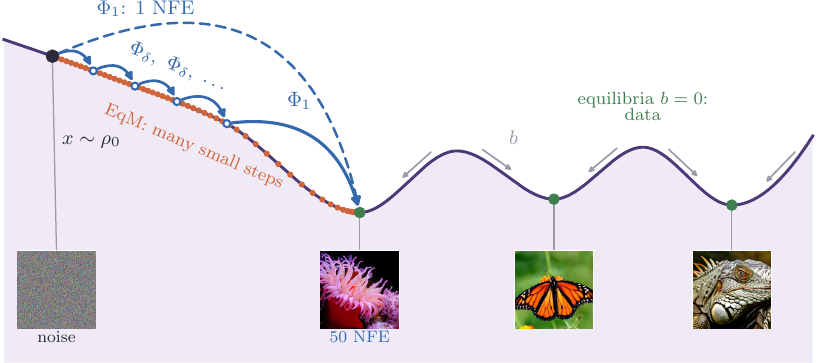}}%
  \resizebox{\textwidth}{!}{\usebox{\efmschem}\hspace{2.5mm}\resizebox*{!}{\ht\efmschem}{{\setlength{\tabcolsep}{0.15mm}\renewcommand{\arraystretch}{0}\begin{tabular}[b]{@{}ccc@{}}\fontsize{3.9}{4.5}\selectfont 1 NFE & \fontsize{3.9}{4.5}\selectfont 4 NFE & \fontsize{3.9}{4.5}\selectfont 50 NFE \\[0.6mm] \includegraphics[height=1cm]{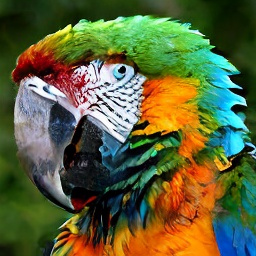} & \includegraphics[height=1cm]{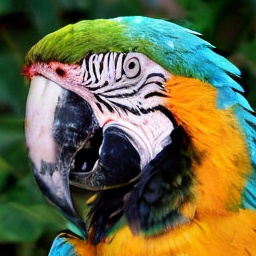} & \includegraphics[height=1cm]{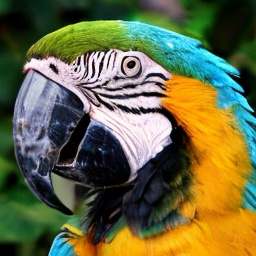} \\[0.3mm] \includegraphics[height=1cm]{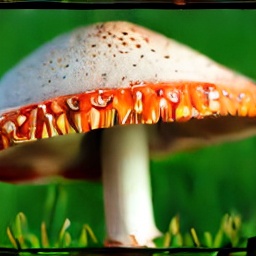} & \includegraphics[height=1cm]{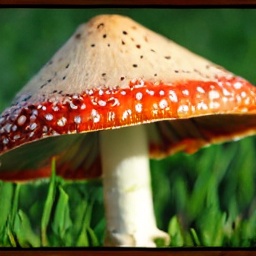} & \includegraphics[height=1cm]{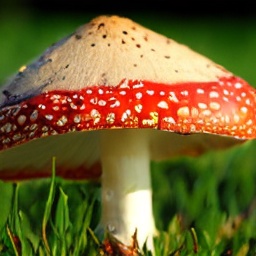} \\[0.3mm] \includegraphics[height=1cm]{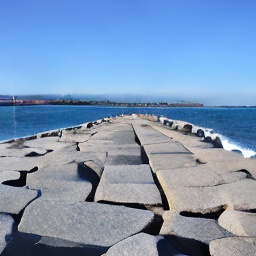} & \includegraphics[height=1cm]{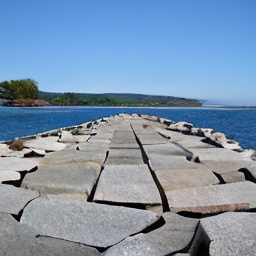} & \includegraphics[height=1cm]{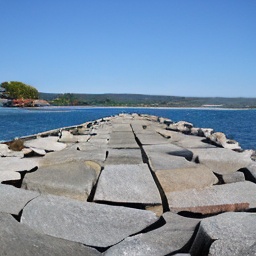} \\\end{tabular}}}}
  \caption{\textbf{Equilibrium Flow Maps (EqFM).} Left: an autonomous field $b$ is a time-independent velocity field
  learned from data, whose trajectories converge to equilibria ($b=0$, green). From noise $x\sim\rho_0$,
  Equilibrium Matching (EqM, orange) follows the field with many small steps
  $x \leftarrow x + \eta\, b(x)$, which shrink near equilibrium. EqFM instead learns the flow map $\Phi_\sigma$, which jumps
  along the same trajectory by any duration $\sigma\in[0,1]$: short advances $\Phi_\delta$ compose and end with the terminal map
  $\Phi_1$, and a single evaluation of $\Phi_1$ (dashed) lands near equilibrium. Right: ImageNet-256 samples from the same
  EqFM model at 1, 4 and 50 NFE.}
  \label{fig:eqfm-overview}\label{fig:eqfm-sample-overview}
\end{figure}

\section{Introduction}
\label{sec:introduction}

Equilibrium-based generative models learn an autonomous dynamics that transports noise toward data equilibria \citep{wang2025equilibrium,sun2025noiseconditioning,lee2026beckmann}. Unlike standard flow- and diffusion-based generative models \citep{sohl2015deep,ho2020denoising,song2021score,lipman2023flow,albergo2023building,albergo2023stochastic,liu2023flow}, the resulting velocity field depends only on the sample's current state and does not depend on time or the present noise level. By construction, its trajectories converge to data over an infinite horizon, allowing sampling to continue without a prescribed stopping time. This makes equilibrium models a compelling setting for iterative refinement, in which additional computation can be deployed at inference time to advance the sample further along the dynamics toward equilibrium. Moreover, recent works have argued that this time independence improves robustness, because the field does not rely on a sampling schedule whose prescribed noise level can drift from that of the sample \citep{saied2026velocity,kadkhodaie2026blind,sahraee2026geometry}.

As with standard flow and diffusion models, numerical integration of the autonomous flow requires many evaluations before a sample approaches equilibrium, leading to a significant computational cost at inference \citep{wang2025equilibrium}. For these time-dependent models, recent efforts on flow maps \citep{boffi2024flowmap,boffi2025consistency,kim2024consistency,frans2024shortcut,zhou2025imm,sabour2025align,tong2025datafree,zhou2025terminal}, consistency models \citep{song2023consistency,song2024improved,geng2025consistency,lu2025scm}, and MeanFlow \citep{geng2025meanflows,zhang2025alphaflow,geng2025improved,lu2026pixel} systematically replace many integration steps with a model that jumps directly between two points in time, enabling one- or few-step generation. Despite this research effort, it remains unclear how to similarly amortize the inference cost of equilibrium-based generative models, whose dynamics evolve over an infinite horizon.

Here, we introduce \emph{Equilibrium Flow Maps} (EqFM), which learn the solution operator of the autonomous flow underlying an equilibrium-based generative model. For an autonomous field, the map takes a single duration corresponding to the time elapsed, rather than separate start and end times. Because this duration can be unbounded, we compactify the infinite horizon onto a finite time interval whose endpoint corresponds to the limiting equilibrium. We show that a single evaluation of the terminal map generates a sample, and that the same network continues to improve sample quality as finite advances are added before the terminal jump (\cref{fig:eqfm-overview}).

Overall, our main contributions can be described as follows:
\begin{itemize}
\item We construct an autonomous flow using an infinite-horizon stochastic interpolant and a corresponding autonomous flow matching objective. We prove that, under a set of technical assumptions, the resulting dynamics transport the source distribution to the target in the infinite-time limit.
\item We introduce a family of autonomous flow maps indexed by a single bounded duration and derive Lagrangian, Eulerian, and semigroup characterizations. Building on flow map self-distillation \citep{boffi2025consistency}, these yield objectives for training directly from data or distilling from a pretrained autonomous field.
\item We develop classifier-free guidance rules that preserve the conditional restoring component of autonomous fields, improving robustness across guidance strengths, and incorporate these guided dynamics into the learned equilibrium flow map.
\item We evaluate EqFM on CIFAR-10 and ImageNet-256, demonstrating one-step generation and the capability for iterative refinement using the same model. On ImageNet-256, EqFM improves from an FID~\citep{heusel2017gans} of $2.90$ at
1 network function evaluation (NFE) to $1.96$ at 8 NFE, within $0.1$ of equilibrium-based models that integrate their field with 500 NFE \citep{wang2025equilibrium,lee2026beckmann}, and continues to improve to $1.87$ at 64 NFE, whereas MeanFlow degrades beyond two steps under the same evaluation protocol.
\end{itemize}


\section{Background}
\label{sec:background}

In this section, we review the necessary background material for our main results.

\paragraph{Stochastic interpolants and flow matching.}
Let $\rho_1\in\mathcal{P}(\R^d)$ denote the data density, and let $\rho_0\in\mathcal{P}(\R^d)$ denote a simple prior density, such as a Gaussian.
Given independent $x_0\sim\rho_0$ and $x_1\sim\rho_1$, we consider the stochastic interpolant~\citep{albergo2023building,albergo2023stochastic}
\begin{equation}
    I_t=\alpha_t x_0+\beta_t x_1, \qquad t\in[0,1],
    \label{eq:linear-interpolant}
\end{equation}
where $\alpha,\beta:[0,1]\to[0,1]$ are differentiable with $\alpha_0=\beta_1=1$ and $\alpha_1=\beta_0=0$.
Its marginal density $\rho_t=\operatorname{Law}(I_t)$ satisfies the continuity equation
$\partial_t\rho_t+\nabla\cdot(\rho_t b_t)=0$ with velocity
\begin{equation}
    b_t(x)=\E[\dot I_t\mid I_t=x]=\E[\dot\alpha_t x_0+\dot\beta_t x_1\mid I_t=x].
    \label{eq:conditional-velocity}
\end{equation}
This velocity can be learned by solving the regression problem
\begin{equation}
    b=\argmin_{\hat b}\,\mathcal{L}_{\mathrm{FM}}(\hat b),
    \qquad
    \mathcal{L}_{\mathrm{FM}}(\hat b)=\int_0^1\E\!\left[\norm{\hat b_t(I_t)-\dot I_t}^2\right]dt.
    \label{eq:fm-loss}
\end{equation}
Samples are then generated by integrating the probability flow~\citep{albergo2023building,albergo2023stochastic,lipman2023flow,liu2023flow}
\begin{equation}
    \dot x_t=b_t(x_t), \qquad x_0\sim\rho_0,
    \label{eq:fm-ode}
\end{equation}
from $t=0$ to $t=1$, which gives $x_1\sim\rho_1$.
Throughout, we use the linear choice $\alpha_t=1-t$ and $\beta_t=t$~\citep{lipman2023flow,liu2023flow}, for which $I_t=(1-t)x_0+tx_1$ and $\dot I_t=x_1-x_0$.

\paragraph{Flow maps.}
Sampling from \eqref{eq:fm-ode} requires numerical integration over a temporal grid $0=t_0<t_1<\cdots<t_K=1$. Each integration step evaluates the learned velocity field to advance the sample from $t_k$ to $t_{k+1}$. Accurate integration can require a fine grid and therefore many network evaluations. To reduce this cost, flow map methods learn the \emph{solution operator} $X:[0,1]^2\times\R^d\to\R^d$, allowing a single network evaluation to replace multiple integration steps between a start time $s$ and an end time $t$ \citep{boffi2024flowmap,boffi2025consistency}.
By definition, the flow map satisfies the jump condition along trajectories of~\eqref{eq:fm-ode},
\begin{equation}
    X_{s,t}(x_s)=x_t, \qquad (s,t)\in[0,1]^2.
    \label{eq:jump-condition}
\end{equation}
Given $X_{s,t}$, a sample from $\rho_1$ can be generated in a single evaluation $x_1=X_{0,1}(x_0)$. More generally, the semigroup property
\begin{equation}
    X_{s,t}=X_{u,t}\circ X_{s,u}, \qquad (s,u,t)\in[0,1]^3,
    \label{eq:nonautonomous-composition}
\end{equation}
enables multi-step sampling on an arbitrary temporal grid, trading additional evaluations for accuracy.
Flow maps can be learned directly from data or distilled from a pretrained velocity field \citep{boffi2024flowmap,boffi2025consistency,kim2024consistency,frans2024shortcut,zhou2025imm,sabour2025align,tong2025datafree,zhou2025terminal}. Related methods include consistency models, which learn maps to the terminal state \citep{song2023consistency,song2024improved,geng2025consistency,lu2025scm}, and MeanFlow, which learns average velocities over finite intervals \citep{geng2025meanflows,zhang2025alphaflow,geng2025improved,lu2026pixel}. For time-dependent dynamics, the evolution depends on both the starting time and the duration, so $X_{s,t}$ takes separate start and end times.

\paragraph{Equilibrium matching.}
Equilibrium Matching (EqM) \citep{wang2025equilibrium} instead learns a single time-independent field $g:\R^d\to\R^d$. Intuitively, EqM drops the time input from flow matching and rescales the interpolant velocity $\dot I_t=x_1-x_0$ by a factor $c:[0,1]\to[0,\infty)$ with $c(1)=0$, so that the target vanishes on the data. We take $g$ to point along the sampling dynamics, reversing the sign convention of \citet{wang2025equilibrium}. Its objective is
\begin{equation}
    g=\argmin_{\hat g}\,\mathcal{L}_{\mathrm{EqM}}(\hat g),
    \qquad
    \mathcal{L}_{\mathrm{EqM}}(\hat g)=\int_0^1\E\!\left[\norm{\hat g(I_t)-c(t)(x_1-x_0)}^2\right]dt,
    \label{eq:eqm-paper-loss}
\end{equation}
Samples are then generated by integrating the resulting autonomous flow $\dot x_\tau=g(x_\tau)$ from $x_0\sim\rho_0$ until it settles near the data, where $g$ vanishes. In Section~\ref{sec:fields}, we show that this construction arises as a particular case of our framework: the rescaling $c$ corresponds to a choice of clock for an infinite-horizon interpolant, which must also be taken into account as a temporal weighting in the loss.

\section{Equilibrium flow maps}
\label{sec:fields}
\label{sec:maps}

In this section, we introduce an infinite-horizon stochastic interpolant
that defines an equilibrium-based generative model, and we show that its autonomous velocity field
yields a valid transport from the source to the target in the infinite-time limit. We then prove that the induced dynamics define
a one-parameter flow map. To make this infinite-time map learnable, we
compactify it into a bounded family of solution operators that can be
learned directly and efficiently.

\subsection{Equilibrium flows on an infinite horizon}
\label{sec:equilibrium-flows}

Throughout, we use $t\in[0,1]$ to denote a bounded interpolation time and $\tau\in[0,\infty)$ to denote the infinite-horizon autonomous time. We first extend the stochastic interpolant of Section~\ref{sec:background} to an infinite horizon. To do so, we map autonomous time to interpolation time with a clock.
\begin{definition}[Clock]
\label{def:clock}
A \emph{clock} is a continuously differentiable function $r:[0,\infty)\to[0,1)$ satisfying
\[
    r_0=0,\qquad \lim_{\tau\to\infty}r_\tau=1,\qquad\qquad
    \dot r_0=1,\qquad \dot r_\tau>0.
\]
\end{definition}
In particular, a clock is a bijection from $[0,\infty)$ onto $[0,1)$. Given a clock $r$ and independent $x_0\sim\rho_0$ and $x_1\sim\rho_1$, we define the infinite-horizon interpolant and its velocity as
\begin{equation}
    I_\tau=x_0+r_\tau(x_1-x_0),
    \qquad
    \dot I_\tau=\dot r_\tau(x_1-x_0).
    \label{eq:infinite-interpolant}
\end{equation}
Thus $I_0=x_0$ and $I_\tau\to x_1$, while $r_\tau$ determines how quickly
the interpolant traverses the fixed segment between noise and data. A canonical example is the exponential clock $r_\tau=1-e^{-\tau}$, for which $I_\tau=e^{-\tau}x_0+(1-e^{-\tau})x_1$ and $\dot I_\tau=e^{-\tau}(x_1-x_0)$, so the interpolant relaxes exponentially toward the data point $x_1$.

We propose to learn an autonomous field by direct regression onto the velocity of this infinite-horizon interpolant. We call this approach \emph{autonomous flow matching} (AFM), with objective
\begin{lavenderbox}
\begin{equation}
    b=\argmin_{\hat b}\,\mathcal{L}_{\mathrm{AFM}}(\hat b),
    \qquad
    \mathcal{L}_{\mathrm{AFM}}(\hat b)=\int_0^\infty\E\!\left[\norm{\hat b(I_\tau)-\dot I_\tau}^2\right]d\tau.
    \label{eq:autonomous-field-loss}
\end{equation}
\end{lavenderbox}
Because $b$ plays the same role as the flow matching velocity $b_t$ in~\eqref{eq:fm-ode}, we use the same notation without the time subscript. The field $b$ defines the autonomous flow
\begin{equation}
    \dot x_\tau=b(x_\tau),
    \qquad x_0\sim\rho_0,
    \qquad \tau\in[0,\infty),
    \label{eq:autonomous-ode}
\end{equation}
in which the same vector field is used at every elapsed time. The following result shows that this flow transports $\rho_0$ to $\rho_1$ in the infinite-time limit.

\begin{restatable}[Infinite-time transport]{theorem}{thmendpoint}
\label{thm:endpoint}
Let $\rho_0=\mathcal N(0,I_d)$, and let $\rho_1$ have a strictly positive $C^1$ density on a compact embedded manifold $\mathcal M\subset\R^d$ of codimension at least two. Suppose that the clock has finite energy, $\int_0^\infty\dot r_\tau^2\,d\tau<\infty$, and that the AFM field $b$ is continuously differentiable with a forward-complete flow on $\R^d\setminus\mathcal M$. Then, under standard regularity conditions, the autonomous flow~\eqref{eq:autonomous-ode} converges almost surely as $\tau\to\infty$ to a limit $x_\infty\in\mathcal M$ with $x_\infty\sim\rho_1$.
\end{restatable}

\Cref{thm:endpoint} shows that the autonomous flow~\eqref{eq:autonomous-ode} transports Gaussian noise to any data distribution supported on a sufficiently low-dimensional manifold.
Because data in typical machine learning applications, such as natural images, are often assumed to concentrate on a low-dimensional manifold~\citep{fefferman2016testing,pope2021intrinsic}, we can use such autonomous flows as a generative model.
The proof builds on the autonomous transport results of Beckmann Transport Models (BTM)~\citep{lee2026beckmann}: we establish regularity of the infinite-horizon AFM field and relate its trajectories, through a change of time, to a reference flow with the correct endpoint distribution.
The full assumptions and proof are given in~Appendix~\ref{app:regression}.

\paragraph{Compactified time.}
Because $\tau$ ranges over the unbounded interval $[0,\infty)$, we do not minimize~\eqref{eq:autonomous-field-loss} directly.
Instead, we change variables to interpolation time $t=r_\tau$ and write $c(t)=\dot r\big(r^{-1}(t)\big)$ for the \emph{clock speed}, the rate at which interpolation time advances per unit of autonomous time.
In interpolation time, the interpolant and its velocity become
\begin{equation}
    I_t=(1-t)x_0+tx_1,
    \qquad
    \dot I_\tau=c(t)(x_1-x_0),
    \label{eq:interpolant-interpolation-time}
\end{equation}
so that $I_t$ is the standard linear interpolant~\citep{albergo2023building,albergo2023stochastic,lipman2023flow,liu2023flow} for every clock.
Since $dt=c(t)\,d\tau$, the AFM objective~\eqref{eq:autonomous-field-loss} becomes
\begin{equation}
    \mathcal{L}_{\mathrm{AFM}}(\hat b)
    =\int_0^1
    \E\!\left[\norm{\hat b(I_t)-c(t)(x_1-x_0)}^2\right]
    \tfrac{dt}{c(t)},
    \label{eq:corrected-loss}
\end{equation}
which is the form we use in practice (\cref{sec:method}). For the exponential clock, $\dot r_\tau=e^{-\tau}=1-r_\tau$, so $c(t)=1-t$.
Equilibrium Matching~\citep{wang2025equilibrium} regresses onto the same target $c(t)(x_1-x_0)$ in~\eqref{eq:eqm-paper-loss}, but uniformly over interpolation time, omitting the weight $1/c(t)$. This weight arises here as a necessary factor in the change of variables from autonomous time to interpolation time.

\subsection{Equilibrium flow maps}
\label{sec:infinite-flow-maps}

In this section, we characterize the flow map of the autonomous dynamics~\eqref{eq:autonomous-ode}. Our key observation is that much of the flow map machinery from standard flow matching carries over to autonomous fields, with the additional simplification that the resulting map depends only on a single time. The flow map $X:[0,\infty)\times\R^d\to\R^d$ of~\eqref{eq:autonomous-ode} sends an initial point $x$ to the state $X_\tau(x)$ reached after evolving the dynamics for duration $\tau$. It can be written explicitly as
\begin{equation}
    X_\tau(x)
    =x+\int_0^\tau b(X_u(x))\,du,
    \qquad X_0(x)=x.
    \label{eq:equilibrium-flow}
\end{equation}
Analogous to the jump condition~\eqref{eq:jump-condition}, along any trajectory of~\eqref{eq:autonomous-ode} the flow map satisfies
\begin{lavenderbox}
\begin{equation}
    X_\tau(x_s)=x_{s+\tau},
    \qquad (s,\tau)\in[0,\infty)^2.
    \label{eq:autonomous-jump-condition}
\end{equation}
\end{lavenderbox}
Because the autonomous flow~\eqref{eq:autonomous-ode} reaches the data only in infinite time, learning this map directly would require estimation over the unbounded horizon $\tau\in[0,\infty)$. To avoid this difficulty, we apply the same change of variables that made the AFM objective tractable in~\eqref{eq:corrected-loss}, now to the duration of the map. We define the compactified duration $\sigma=r_\tau\in[0,1)$, which maps the infinite horizon onto a bounded interval and sends the terminal point $\tau=\infty$ to $\sigma=1$. We then define the compactified flow map $\Phi:[0,1)\times\R^d\to\R^d$ by
\begin{lavenderbox}
\begin{equation}
    \Phi_\sigma=X_{r^{-1}(\sigma)},
    \qquad
    X_\tau=\Phi_{r_\tau}.
    \label{eq:compactified-map}
\end{equation}
\end{lavenderbox}

This gives an exact correspondence between infinite autonomous time and
compactified time without changing the underlying flow.

Just as for the flow map of a time-dependent field \citep{boffi2024flowmap,boffi2025consistency}, the compactified map satisfies three identities, each of which we show in Section~\ref{sec:method} leads to an efficient learning algorithm.

\begin{lavenderbox}
\begin{restatable}[Compactified flow map]{theorem}{thmcharacterizations}
\label{thm:compactified-characterizations}
\label{thm:compactified-flow-map-restated}
Let $r$ be a clock as in Definition~\ref{def:clock} with clock speed $c(\sigma)=d\sigma/d\tau$ along $\sigma=r_\tau$, and let $\Phi$ denote the compactified flow map~\eqref{eq:compactified-map}. If $b$ is continuously differentiable on an open set $\Omega\subseteq\R^d$ and its trajectories remain in $\Omega$ for all finite times, then:
\begin{enumerate}[label=(\roman*)]
    \item The flow map $\Phi$ solves the Lagrangian equation
    \begin{equation}
        c(\sigma)\partial_\sigma \Phi_\sigma(x)=b(\Phi_\sigma(x)),
        \qquad \forall\,(\sigma,x)\in[0,1)\times\Omega.
        \label{eq:lagrangian}
    \end{equation}
    \item The flow map $\Phi$ solves the Eulerian equation
    \begin{equation}
        c(\sigma)\partial_\sigma \Phi_\sigma(x)=\nabla_x \Phi_\sigma(x)b(x),
        \qquad \forall\,(\sigma,x)\in[0,1)\times\Omega.
        \label{eq:eulerian}
    \end{equation}
    \item The flow map $\Phi$ satisfies the semigroup property
    \begin{equation}
        \Phi_{r_{\tau_1+\tau_2}}=\Phi_{r_{\tau_2}}\circ\Phi_{r_{\tau_1}},
        \qquad \forall\,(\tau_1,\tau_2)\in[0,\infty)^2.
        \label{eq:semigroup}
    \end{equation}
\end{enumerate}
\end{restatable}
\end{lavenderbox}
The proof is given in~Appendix~\ref{app:proof-characterizations}.

Here $c$ is the clock speed of~\eqref{eq:corrected-loss}, now evaluated in compactified time. As the clock slows near $\sigma=1$, a bounded interval of $\sigma$ covers an unbounded stretch of $\tau$.

The Lagrangian condition characterizes the compactified map through an ODE along trajectories, and the Eulerian condition through a transport PDE, both written in compactified time. The semigroup condition states that any two jumps can be replaced by a single jump, and specifies how to do so in compactified time: add the two durations in autonomous time, then map the sum back through the clock.

Conversely, each of these conditions uniquely determines $\Phi$ once its behavior at $\sigma=0$ is fixed (Appendix~\ref{app:proof-uniqueness}). Each condition therefore yields both a distillation algorithm, given a pretrained teacher field, and a self-distillation algorithm for direct training, as we show in \cref{sec:method}. The latter rests on the following tangent condition, obtained by evaluating the Lagrangian condition at $\sigma=0$.

\begin{lavenderbox}
\begin{restatable}[Tangent condition]{corollary}{cortangent}
\label{cor:tangent}
Under the assumptions of Theorem~\ref{thm:compactified-characterizations}, for every $x\in\Omega$,
\begin{equation}
    \lim_{\sigma\to0}\partial_\sigma \Phi_\sigma(x)=b(x).
    \label{eq:tangent}
\end{equation}
In particular, writing the flow map in the form
\begin{equation}
    \Phi_\sigma(x)=x+\sigma v_\sigma(x)
    \label{eq:flow-map-ansatz}
\end{equation}
with $v$ continuous at $\sigma=0$ gives
\begin{equation}
    v_0(x)=b(x).
    \label{eq:tangent-origin}
\end{equation}
\end{restatable}
\end{lavenderbox}
The proof is given in~Appendix~\ref{app:proof-characterizations}.

\paragraph{Compactified sampling.}
The terminal map $\Phi_1(x):=\lim_{\tau\to\infty}X_\tau(x)$ sends $\rho_0$-almost every starting point directly to its equilibrium $x_\infty$, so under Theorem~\ref{thm:endpoint} a single evaluation $\Phi_1(x_0)$ with $x_0\sim\rho_0$ produces a sample from $\rho_1$. More generally, for any durations $\sigma_1,\ldots,\sigma_K\in[0,1]$ with $\sigma_K=1$, EqFM iterates
\begin{equation}
    x^{(k)}=\Phi_{\sigma_k}(x^{(k-1)}),
    \qquad k=1,\ldots,K,
    \qquad x^{(0)}\sim\rho_0.
    \label{eq:eqfm-sampler}
\end{equation}
By the semigroup condition~\eqref{eq:semigroup}, each intermediate step advances along the same autonomous trajectory, so additional steps refine a sample rather than restart it. In practice, we use $K-1$ finite durations followed by the terminal map $\Phi_1$, where $K=1$ recovers one-step generation. For the exact map, the state after $\Phi_1$ is already at equilibrium, so further evolution leaves it unchanged.


\section{Method}
\label{sec:method}

In this section, we first derive objectives for learning the equilibrium flow map, both directly from data and by distillation from a pretrained field. We then adapt classifier-free guidance to autonomous fields.

\subsection{Learning the flow map}
\label{sec:learning}

The tangent condition~\eqref{eq:tangent} allows us to learn the autonomous field and its flow map within a
single network. We parametrize the map as
\begin{equation}
    \hat\Phi_\sigma(x)=x+\sigma\hat v_\sigma(x),
    \label{eq:method-param}
\end{equation}
which enforces $\hat\Phi_0(x)=x$. By Corollary~\ref{cor:tangent}, the exact map satisfies
$v_0=b$, so the prediction at zero duration can be trained by autonomous
flow matching. To learn finite advances, we additionally enforce one of the flow map
characterizations from Theorem~\ref{thm:compactified-characterizations}. Following
\citet{boffi2025consistency}, this gives a self-distillation objective.
Because we train the map over $\sigma\in[0,1)$, we refer to the boundary $\sigma=0$ as the \emph{origin} and to durations $0<\sigma<1$ as the \emph{interval}, and name the corresponding objectives accordingly.

\begin{restatable}[Self-distillation]{proposition}{propselfdistillation}
\label{prop:self-distillation}
Suppose the assumptions of Theorem~\ref{thm:endpoint} hold, and consider the objective
\begin{equation}
    \mathcal L(\hat v)
    =\mathcal L_{\mathrm{AFM}}(\hat v_0)
    +\alpha\,\mathcal L_{\mathrm{interval}}(\hat v),
    \qquad \alpha>0,
    \label{eq:method-self-distill}
\end{equation}
where $\mathcal L_{\mathrm{AFM}}$ is the autonomous flow matching objective~\eqref{eq:corrected-loss} applied at the origin, and the interval objective can be taken to be any one of the following:
\begin{enumerate}[label=(\roman*)]
\item The Lagrangian loss,
\begin{equation}
    \mathcal L_{\mathrm{Lag}}(\hat v)
    =\E_{x_0,x_1,t,\sigma}\!\left[\norm{
    c(\sigma)\partial_\sigma\hat\Phi_\sigma(I_t)
    -\hat v_0\big(\hat\Phi_\sigma(I_t)\big)}^2\right].
    \label{eq:loss-lagrangian}
\end{equation}
\item The Eulerian loss,
\begin{equation}
    \mathcal L_{\mathrm{Eul}}(\hat v)
    =\E_{x_0,x_1,t,\sigma}\!\left[\norm{
    c(\sigma)\partial_\sigma\hat\Phi_\sigma(I_t)
    -\nabla_x\hat\Phi_\sigma(I_t)\hat v_0(I_t)}^2\right].
    \label{eq:loss-eulerian-residual}
\end{equation}
\item The semigroup loss,
\begin{equation}
    \mathcal L_{\mathrm{Sg}}(\hat v)
    =\E_{x_0,x_1,t,\tau_1,\tau_2}\!\left[\norm{
    \hat\Phi_{r_{\tau_1+\tau_2}}(I_t)
    -\hat\Phi_{r_{\tau_2}}\big(\hat\Phi_{r_{\tau_1}}(I_t)\big)}^2\right].
    \label{eq:loss-semigroup}
\end{equation}
\end{enumerate}
Here $I_t=(1-t)x_0+tx_1$ with independent $x_0\sim\rho_0$ and $x_1\sim\rho_1$, and the interpolation time $t\in(0,1)$, the duration $\sigma\in(0,1)$, and the autonomous durations $\tau_1,\tau_2>0$ are all drawn from a distribution with positive density.
Then the unique minimizer of~\eqref{eq:method-self-distill} is $\hat v=v$, where $\Phi_\sigma(x)=x+\sigma v_\sigma(x)$ is the compactified flow map. In particular, $\hat\Phi=\Phi$.
\end{restatable}

Intuitively, the autonomous flow matching term fixes $\hat v_0=b$, and the interval loss then propagates this field to finite durations through the chosen characterization. The proof is given in~Appendix~\ref{app:proof-self-distillation}.

\paragraph{Distillation from a pretrained field.}
If an autonomous teacher $b_{\mathrm{teacher}}$ is available, we may replace the autonomous flow matching term in~\eqref{eq:method-self-distill} with
\begin{equation}
    \mathcal L_{\mathrm{origin}}^{\mathrm{teacher}}(\hat v)
    =\E\!\left[\norm{\hat v_0(I_t)-b_{\mathrm{teacher}}(I_t)}^2\right].
    \label{eq:method-origin-distill}
\end{equation}
In the Lagrangian and Eulerian losses, we likewise replace $\hat v_0$ with $b_{\mathrm{teacher}}$, while the semigroup loss remains unchanged because its target is constructed entirely from flow map predictions.
It then follows by an identical argument that the minimizer is the compactified flow map of the teacher flow $\dot x_\tau=b_{\mathrm{teacher}}(x_\tau)$. A separate autonomous teacher can itself be learned by minimizing the
AFM objective with a field network, as summarized in Algorithm~\ref{alg:field-training}.

\subsection{Practical considerations}
\label{sec:practical}

The objectives above characterize the flow map exactly, but optimizing them efficiently and stably requires a few additional choices. In practice, we find two to be important: bounding the singular weight in the autonomous flow matching term, and using stop-gradient regression targets for the interval losses.

\paragraph{Regularizing the weight.}
For direct training,
the autonomous flow matching term contains the weight $1/c(t)$, which is singular at $t=1$ and can introduce numerical difficulties.
To avoid this, for initial autonomous-field training,
we truncate the interpolation time to $t\sim\operatorname{Unif}[0,1-\varepsilon]$,
$\varepsilon=10^{-3}$. For EqFM, we instead use the smoothed weight $1/(c(t)+\delta)$ with $\delta=10^{-2}$ (Appendix~\ref{app:details}); we found that
this keeps training as stable as truncation while covering the full range of $t$
and $\sigma$.

\paragraph{Stop-gradient targets.}
When using the interval losses, we find it important to leverage stop-gradients to control the flow of learning signal. For the differential Lagrangian and Eulerian losses, we rearrange the defining equation to obtain a suitable regression target. In particular, writing $g=\hat v_0$ for direct training and $g=b_{\mathrm{teacher}}$ for teacher distillation, the targets for the Lagrangian, Eulerian, and semigroup objectives are given by
\begin{align}
    T^{\mathrm{Lag}}_\sigma(x)
    & =g\big(\hat\Phi_\sigma(x)\big)
    +(1-c(\sigma))\hat v_\sigma(x)
    -\sigma c(\sigma)\partial_\sigma\hat v_\sigma(x),
    \label{eq:method-target-lagrangian}\\
    T^{\mathrm{Eul}}_\sigma(x)
    & =\nabla_x\hat\Phi_\sigma(x)g(x)
    +(1-c(\sigma))\hat v_\sigma(x)
    -\sigma c(\sigma)\partial_\sigma\hat v_\sigma(x),
    \label{eq:method-target}\\
    T^{\mathrm{Sg}}_\sigma(x)
    & =\frac{\sigma_1}{\sigma}\,\hat v_{\sigma_1}(x)
    +\frac{\sigma_2}{\sigma}\,\hat v_{\sigma_2}\big(\hat\Phi_{\sigma_1}(x)\big),
    \qquad \sigma=r_{\tau_1+\tau_2},\quad \sigma_i=r_{\tau_i}.
    \label{eq:method-target-semigroup}
\end{align}
The semigroup target follows by substituting the parametrization~\eqref{eq:method-param} into both sides of the semigroup property~\eqref{eq:semigroup}.
For any of these choices, we minimize
\begin{equation}
    \mathcal L_{\mathrm{interval}}(\hat v)
    =\E_{x_0,x_1,t,\sigma}\!\left[\norm{\hat v_\sigma(I_t)-\sg(T_\sigma(I_t))}^2\right].
    \label{eq:loss-lag-eul}
\end{equation}
Regressing the Lagrangian or Eulerian residual directly would multiply the supervised prediction $\hat v_\sigma$ by $c(\sigma)$, which vanishes as $\sigma\to1$, so the terminal map used for one-step generation would receive a vanishing learning signal. The rearrangements above instead regress $\hat v_\sigma$ with unit weight onto a target with the same fixed point. Algorithm~\ref{alg:distillation}
summarizes direct training. We give further details, such as how we sample durations, normalize the loss, and make other dataset-specific choices, in~Appendix~\ref{app:details}.

\smallskip
\noindent
\begin{minipage}[t]{0.42\linewidth}
\vspace{0pt}
\small
\hrule
\smallskip
\refstepcounter{algorithm}\label{alg:field-training}%
\textbf{Algorithm \thealgorithm}\enspace Field training
\smallskip
\hrule
\begin{algorithmic}
\Require Field $\hat b$; clock speed $c$; cutoff $\varepsilon$
\While{not converged}
  \State Draw $x_0\sim\rho_0$ and $x_1\sim\rho_1$
  \State Draw $t\sim\operatorname{Unif}[0,1-\varepsilon]$
  \State $I_t\gets(1-t)x_0+t x_1$
  \State $L\gets c(t)^{-1}\norm{\hat b(I_t)-c(t)(x_1-x_0)}^2$
  \State Update $\hat b$ by a gradient step on $L$
\EndWhile
\end{algorithmic}
\hrule
\end{minipage}
\hfill
\begin{minipage}[t]{0.55\linewidth}
\vspace{0pt}
\small
\hrule
\smallskip
\refstepcounter{algorithm}\label{alg:distillation}%
\textbf{Algorithm \thealgorithm}\enspace EqFM self-distillation
\smallskip
\hrule
\begin{algorithmic}
\Require Map $\hat\Phi_\sigma(x)=x+\sigma\hat v_\sigma(x)$; clock $r$ with speed $c$;
offset $\delta$; weight $\alpha$; target $T\in\{T^{\mathrm{Lag}},T^{\mathrm{Eul}},T^{\mathrm{Sg}}\}$
\While{not converged}
  \State Draw $x_0\sim\rho_0$, $x_1\sim\rho_1$, and $t\sim\operatorname{Unif}[0,1]$
  \State $I_t\gets(1-t)x_0+t x_1$
  \State $L_{\mathrm{AFM}}\gets (c(t)+\delta)^{-1}\norm{\hat v_0(I_t)-c(t)(x_1-x_0)}^2$
  \State Draw $\sigma\in(0,1)$ \Comment{$\sigma=r_{\tau_1+\tau_2}$ for $T^{\mathrm{Sg}}$}
  \State $L_{\mathrm{int}}\gets\norm{\hat v_\sigma(I_t)-\sg(T_\sigma(I_t))}^2$ with $g=\hat v_0$
  \State Update $\hat v$ by a gradient step on $L_{\mathrm{AFM}}+\alpha L_{\mathrm{int}}$
\EndWhile
\end{algorithmic}
\hrule
\end{minipage}
\smallskip


\begin{figure}[t]
\centering
\includegraphics[width=\linewidth]{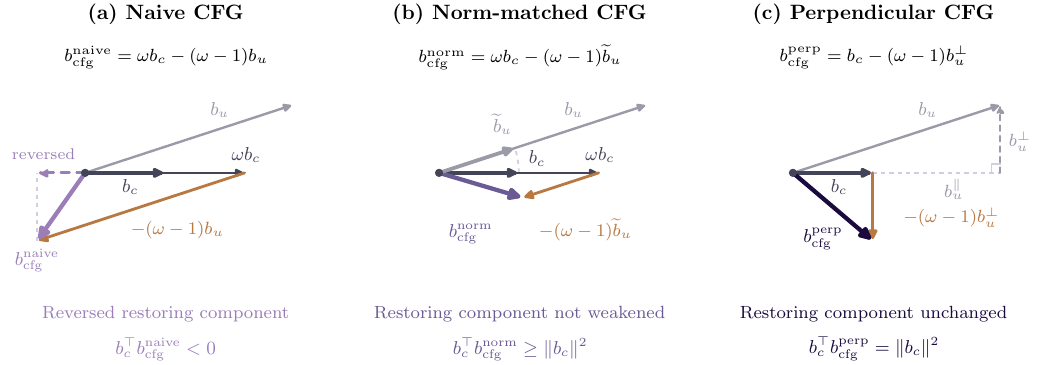}
\caption{\textbf{Guidance geometry.}
All panels use the same fields $b_c=b(x;c)$ and $b_u=b(x;\varnothing)$, with $\omega>1$.
Naive CFG reverses the component along $b_c$ in the illustrated case.
Norm matching uses $\widetilde b_u=\norm{b_c}b_u/\norm{b_u}$ to prevent weakening
this component, while perpendicular guidance preserves it exactly.
Copper arrows are unconditional corrections; dashed lines indicate projections.}
\label{fig:cfg-geometry}
\end{figure}

\subsection{Classifier-free guidance}
\label{sec:cfg}
Let $c$ denote a class label and $\varnothing$ a null token, so that $b(x;c)$ and $b(x;\varnothing)$ are the conditional and unconditional autonomous fields. Naive classifier-free guidance (CFG)~\citep{ho2022classifier} in the autonomous setting with scale $\omega$ is given by
\begin{equation}
    b_{\mathrm{cfg}}(x;c)=\omega\,b(x;c)-(\omega-1)\,b(x;\varnothing).
    \label{eq:cfg-naive}
\end{equation}
For autonomous fields, which have no time input, the conditional and unconditional fields can have very different magnitudes at the same state. In particular, even though the guided field~\eqref{eq:cfg-naive} vanishes on the class-$c$ data, the rates of decay of the two fields can differ significantly near the class-$c$ manifold. Moreover, the subtraction in~\eqref{eq:cfg-naive} can cancel or even reverse the attraction toward the conditional data as $\omega$ grows (Appendix~\ref{app:cfg-time}).

\paragraph{Preserving the attractive force.}
To avoid this, we propose to modify the unconditional term so that guidance never weakens the attractive force toward the conditional data. Writing $\hat e=b(x;c)/\norm{b(x;c)}$ for the conditional direction, we require the guided field $b_\omega$ to satisfy
\begin{equation}
    \hat e^\top b_\omega(x;c)\ge\norm{b(x;c)}
    \qquad\text{for all } \omega\ge1,
    \label{eq:cfg-requirement}
\end{equation}
so that its attractive force toward the conditional data is at least as strong as that of the conditional field alone. This requirement leads to two natural options.

\paragraph{Norm matching.}
The first option rescales the unconditional field, which we call \emph{norm matching},
\begin{equation}
    b_{\mathrm{norm}}(x;c)=\omega\,b(x;c)-(\omega-1)\tfrac{\norm{b(x;c)}}{\norm{b(x;\varnothing)}}\,b(x;\varnothing).
    \label{eq:cfg-norm}
\end{equation}
Since $\hat e^\top b(x;\varnothing)\le\norm{b(x;\varnothing)}$, norm matching satisfies~\eqref{eq:cfg-requirement}, retaining at least the original attractive force toward the conditional data.

\paragraph{Perpendicular guidance.}
The second option removes the component of the unconditional field along the conditional one. Letting
\[
    b^\perp(x;\varnothing)=b(x;\varnothing)-\big(\hat e^\top b(x;\varnothing)\big)\,\hat e
\]
denote the part of the unconditional field orthogonal to $\hat e$, we define \emph{perpendicular guidance},
\begin{equation}
    b_{\mathrm{perp}}(x;c)=b(x;c)-(\omega-1)\,b^\perp(x;\varnothing).
    \label{eq:cfg-perp}
\end{equation}
Perpendicular guidance satisfies~\eqref{eq:cfg-requirement} with equality, retaining the attractive force toward the conditional data exactly. It is related to projected CFG in diffusion models~\citep{apg}.
\Cref{fig:cfg-geometry} illustrates the three guidance rules.

\paragraph{Guided flow maps.}
Guiding each jump at sampling time would double its cost. Following iMF~\citep{geng2025improved}, we instead give the network the guidance weight $\omega$ as an input and train it by self-distillation to output the norm-matched guided field~\eqref{eq:cfg-norm} directly, so each jump costs 1 NFE. Appendix~\ref{app:guided-objective} gives the full objective.

\section{Related work}
\label{sec:related}


\paragraph{Flow and diffusion-based generative models.}
Diffusion models~\citep{sohl2015deep,ho2020denoising,song2021score} generate samples by progressively reversing a noise process, with deterministic sampling possible through probability-flow ODEs~\citep{song2021score}. Flow matching~\citep{lipman2023flow}, stochastic interpolants~\citep{albergo2023building,albergo2023stochastic}, and rectified flows~\citep{liu2023flow} instead provide objectives for learning velocity fields that transport noise to data. Both approaches define time-dependent dynamics over a finite horizon, whose numerical integration requires multiple network evaluations. EqFM instead considers autonomous dynamics that converge to the data distribution over an infinite horizon, and amortizes integration by learning the solution operator.

\paragraph{Equilibrium-based generative models.}
EqM~\citep{wang2025equilibrium} learns an autonomous field by regressing it against the rescaled velocity $c(t)(x_1-x_0)$ uniformly over interpolation time~\eqref{eq:eqm-paper-loss}. For each $t$, EqM has the same target as AFM~\eqref{eq:corrected-loss}; however, it omits the $1/c(t)$ weight that appears in the change of variables. This difference can bias the field, as independently observed by \citet{lee2026beckmann}; \cref{app:clock-weighting} isolates this weighting in a controlled checkerboard experiment. Sampling from EqM relies on an integration or gradient descent scheme and requires calling the network many times.
Beckmann Transport Models (BTM)~\citep{lee2026beckmann} learn the terminal map of an autonomous flow directly, by enforcing a stationarity condition along the field. This condition follows from our semigroup property (Appendix~\ref{app:relation-btm}), so BTM amounts to consistency training~\citep{song2023consistency} for the endpoint map $\Phi_1$.
EqFM keeps the $1/c(t)$ weight that EqM drops, and amortizes integration over any duration into the flow map. Unlike BTM, which only learns the endpoint map, it natively supports continued refinement without re-noising. In our experiments, we observe that learning the full flow map leads to more stable training and that multistep sampling with the full flow map improves sample quality. This mirrors how, for time-dependent fields, learning the full flow map is more stable than the original consistency training objective of \citet{song2023consistency}~\citep{song2024improved,kim2024consistency,boffi2024flowmap,boffi2025consistency,geng2025meanflows,sabour2025align}.
Drifting models~\citep{deng2026drifting} use a different notion of equilibrium: an attraction--repulsion field depends on the current generated distribution during training and vanishes when it matches the target distribution. Drifting thus learns a one-step generator and relies on equilibrium during training, whereas EqFM reaches equilibrium at sampling time, with fixed weights. Appendix~\ref{sec:relation-drifting} develops this analogy and its limitations.

\paragraph{Flow maps and consistency models.}
Consistency models~\citep{song2023consistency,song2024improved,geng2025consistency,lu2025scm} amortize the integration of finite-horizon generative dynamics by learning maps from intermediate states to the final sample, requiring re-noising for multistep refinement. Flow map and MeanFlow methods~\citep{boffi2024flowmap,boffi2025consistency,kim2024consistency,frans2024shortcut,zhou2025imm,sabour2025align,tong2025datafree,zhou2025terminal,geng2025meanflows,zhang2025alphaflow,geng2025improved,lu2026pixel} instead learn jumps between arbitrary times, enabling one- or few-step generation and multistep sampling without re-noising. Many of these methods can be understood through semigroup, Lagrangian, or Eulerian characterizations~\citep{boffi2025consistency}. EqFM amortizes autonomous dynamics using these characterizations, but its dynamics evolve over an infinite horizon and its flow map depends only on a single compactified duration, so the same model can keep refining samples as they approach equilibrium.

\paragraph{Looped and recurrent architectures.}
Looped transformers and deep equilibrium models increase test-time computation by repeatedly applying a shared transformation~\citep{dehghani2019universal,bai2019deep,giannou2023looped,yang2024looped,geiping2025scaling}. Recent work has introduced fixed-point iterations within self-conditioned flow models~\citep{yoo2026selfconditioned} and recurrent states iterated separately from the flow integration~\citep{helbling2026flow,suleymanzade2026thinkingloopedflows}. \citet{lin2026dataspace} instead iteratively refine predictions directly in data space. EqFM unifies these fixed point iterations with the generative transport as $\Phi_\delta$ defines a fixed point iterator: repeatedly applying it advances along an autonomous flow toward a data equilibrium.

\section{Experiments}
\label{sec:experiments}

We first compare EqFM with time-dependent flow maps under controlled training conditions on CIFAR-10.
We then evaluate generation quality, inference scaling, and sampling flexibility on ImageNet-256, including broader comparisons across methods with different training setups.

We evaluate flow map generation on CIFAR-10~\citep{krizhevsky2009learning} and
ImageNet-256~\citep{deng2009imagenet} using the Fr\'echet inception distance (FID)~\citep{heusel2017gans}, as a
function of the number of network function evaluations (NFE) at sampling time. CIFAR-10 models are unconditional and
operate in pixel space. ImageNet-256 models are class-conditional and operate on $32\times32\times4$ latents of the
Stable Diffusion VAE. FID is computed from 50k samples.




\subsection{CIFAR-10 training from scratch}

We train EqFM from random initialization by self-distillation, without a teacher
or guidance. We compare with the Lagrangian (LSD) and progressive (PSD) self-distillation methods of
\citet{boffi2025consistency}, which learn a flow map with separate start and end times. LSD gives their lowest FID at each
reported NFE. \ADD{The LSD/PSD comparisons match the EDM2
U-Net~\citep{karras2024analyzing}, batch size, and number of training steps;}
we report their published FIDs (Appendix~\ref{app:details}). EqFM with the Eulerian loss has lower FID than LSD at every reported NFE
(Table~\ref{tab:cifar_compute}). Its FID decreases from $4.83$ at 1 NFE to $2.93$ at 16 NFE, compared with $8.10$ and $3.57$ for LSD. Appendix~\ref{app:cifar-losses} compares other interval losses.

As an additional comparison, we train improved MeanFlow
(iMF)~\citep{geng2025improved} for the same 400k steps and batch size 512 as EqFM.
We follow MeanFlow's architecture and learning rate~\citep{geng2025meanflows} to retain its tuned recipe,
using a similarly sized backbone with an auxiliary training-only velocity head (\cref{app:cifar-imf}).

\ADD{At matched training steps and batch size, iMF performs better at
1--2 NFE, while EqFM improves steadily with NFE and reaches a lower best
FID (2.93 versus 3.42 at 16 NFE).}

\begin{table}[t]
\centering
\small
\setlength{\tabcolsep}{4pt}
\begin{minipage}[t]{0.53\linewidth}
\centering

\setlength{\tabcolsep}{3pt}
\begin{tabular}{lrrrrr}
\toprule
$K$ & 1 & 2 & 4 & 8 & 16 \\
\midrule
LSD~\citep{boffi2025consistency} & 8.10 & 4.37 & 3.34 & 3.33 & 3.57 \\
PSD-M~\citep{boffi2025consistency} & 12.81 & 8.43 & 5.96 & 5.07 & 4.64 \\
PSD-U~\citep{boffi2025consistency} & 13.61 & 7.95 & 6.03 & 5.32 & 5.16 \\
\ADD{iMF~\citep{geng2025improved}} & \ADD{\textbf{3.88}} & \ADD{\textbf{4.07}} & \ADD{6.87} & \ADD{4.88} & \ADD{3.42} \\
EqFM   & 4.83 & 4.15 & \textbf{3.01} & \textbf{2.96} & \textbf{2.93} \\
\bottomrule
\end{tabular}
\captionof{table}{\textbf{CIFAR-10 training from scratch.}
FID-50k at $K$ NFE. LSD, PSD-M, PSD-U: published FIDs of the two-time flow maps of \citet{boffi2025consistency}, trained from scratch with Lagrangian (LSD) or progressive (PSD) self-distillation; PSD-M and PSD-U place the intermediate time of the progressive target at the midpoint or uniformly at random. EqFM: Eulerian loss, with one
checkpoint for all $K$, with EMA rate, checkpoint, and jump sizes selected on FID
(Appendix~\ref{app:details}). \ADD{iMF is our rerun (\cref{app:cifar-imf}).}}
\label{tab:cifar_compute}

\end{minipage}\hfill
\begin{minipage}[t]{0.43\linewidth}
\centering

\begin{tabular}{lccc}
\toprule
$\omega$ & Naive & Norm & Perp. \\
\midrule
$1.5$ & $2.00$ & $2.00$ & $2.01$ \\
$5$ & $14.69$ & $12.35$ & $11.44$ \\
$10$ & $43.34$ & $10.77$ & $11.90$ \\
\bottomrule
\end{tabular}
\captionof{table}{\textbf{ImageNet-256 classifier-free guidance.}
FID-50k of the pretrained autonomous field for each guidance rule.
All rules perform similarly at $\omega=1.5$; stabilization reduces degradation at larger weights.}
\label{tab:cfg-imagenet}
\end{minipage}
\end{table}

\subsection{ImageNet-256 generation}

\paragraph{Training setup and comparison scope.}
We initialize the autonomous field from pretrained SiT-XL/2~\citep{ma2024sit} and train it for 480k steps,
then initialize EqFM from this field and train for 400k self-distillation steps with the Eulerian loss.
At batch size 256, these stages correspond to approximately 96 and 80 epochs, in addition to SiT pretraining (Appendix~\ref{app:details}).
EqFM uses the same SiT-XL/2 backbone, and no external teacher is evaluated during EqFM training.
The broader comparisons below are not compute matched: methods differ in initialization, supervision, and training budgets.
We use them to contextualize generation quality and inference cost.
For reference, BTM trains its XL/2 map for 1,280 epochs~\citep[Appendix~J.2]{lee2026beckmann}.

\paragraph{Sampling.}
Guidance enters as a network input $\omega$ (Appendix~\ref{app:guided-objective}), selected per NFE
(Appendix~\ref{app:omega-sweep}), so each jump costs 1 NFE. For $K$ NFE, we use $\sigma_k=1/(K-k+1)$ for $k=1,\ldots,K$ in~\eqref{eq:eqfm-sampler}, ending with the
terminal map $\sigma_K=1$. Under the exponential clock, these durations are equal steps in the interpolation time.

\begin{figure}[t]
\centering
\includegraphics[width=0.8\linewidth]{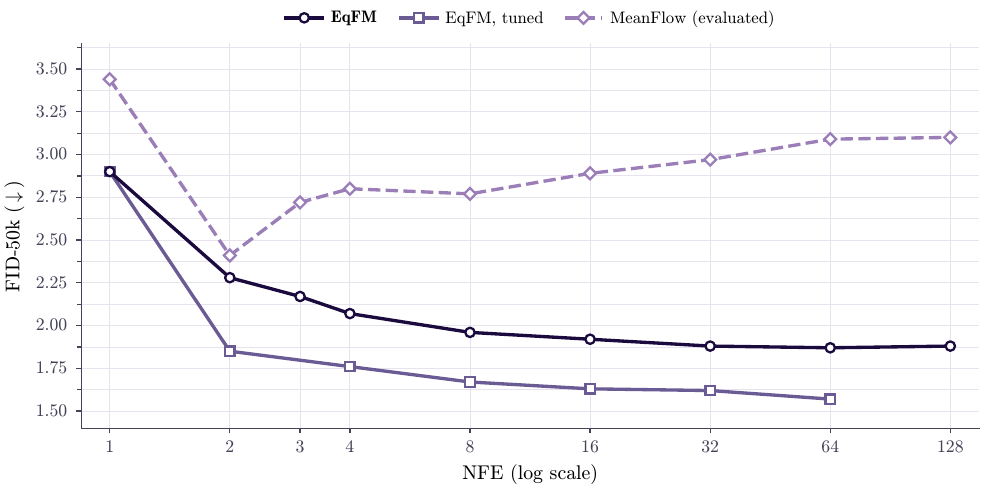}
\caption{\textbf{FID versus NFE on ImageNet-256.}
EqFM and the released MeanFlow-XL/2 checkpoint, evaluated with the same FID protocol. EqFM keeps improving with more NFE, and tuning its sampler improves it further, whereas MeanFlow is best at 2 NFE and degrades with more NFE. Published few-step baselines are compared in \cref{tab:broader-comparison}.}
\label{fig:imagenet-step-scaling}

\vspace{2pt}
{\centering
\small
\begin{tabular}{lrrrrr}
\toprule
NFE & 1 & 2 & 4 & 8 & 64 \\
\midrule
EqFM & 2.90 & 2.28 & 2.07 & 1.96 & 1.87 \\
EqFM, tuned sampler & 2.90 & 1.85 & 1.76 & 1.67 & 1.57 \\
\bottomrule
\end{tabular}
\captionof{table}{\textbf{ImageNet-256 with a tuned sampler.} FID-50k of the EqFM model in \cref{tab:imagenet-flow-map}. Tuned sampler: for 2, 4, and 8 NFE, we sweep the jump sizes and the guidance weight of each jump on this checkpoint and keep the setting with the lowest FID on 10k samples; for 64 NFE, each of the first seven jumps of the tuned 8-NFE schedule is split into equal smaller jumps. The 1-NFE sampler is untuned (Appendix~\ref{app:tuned-schedules}).}
\label{tab:imagenet-tuned}
\par}
\end{figure}

\paragraph{Inference scaling.}
With the fixed schedule above, EqFM improves from FID $2.90$ at 1 NFE to $1.96$ at 8 NFE and $1.87$ at 64 NFE.
Under the same FID evaluation protocol, the released MeanFlow-XL/2 checkpoint has higher FID at every evaluated NFE and degrades beyond two steps (Figure~\ref{fig:imagenet-step-scaling}).

\paragraph{Broader comparisons.}
EqFM's 64-NFE FID is comparable to the published autonomous-field results of EqM~\citep{wang2025equilibrium} ($1.90$)
and BTM~\citep{lee2026beckmann} ($1.87$), both using 500 NFE.
Without guidance ($\omega=1$), EqFM also achieves lower FID than BTM's terminal map at 1 NFE ($9.79$ versus $17.58$)
and 5 NFE ($5.34$ versus $16.53$).
Table~\ref{tab:broader-comparison} reports these comparisons across the different training setups.

\paragraph{Sampler tuning.}
Tuning jump sizes and guidance on the same checkpoint further improves FID to $1.67$ at 8 NFE and $1.57$ at 64 NFE
(Table~\ref{tab:imagenet-tuned}; Appendix~\ref{app:tuned-schedules}).

\paragraph{Starting-time mismatch.}
Time-conditioned maps must supply a starting time at every step.
\citet{saied2026velocity} show that sampled states can lag behind their prescribed
model time and that correcting this input improves flow matching generation.
We test a related, per-sample correction for MeanFlow: a separately trained network
estimates the current state's noise level and supplies it as the starting-time input.
This alleviates MeanFlow's degradation with more sampling steps, reducing FID from
$2.97$ to $2.67$ at 32 NFE (Appendix~\ref{app:meanflow-time}). EqFM needs no
prescribed starting time and continues to improve with more steps
(\cref{fig:imagenet-step-scaling}).
Appendix~\ref{app:robustness} reports a complementary test with unannounced
sampling perturbations (\cref{fig:perturb}).

\paragraph{Fixed-point sampling.}
Because data points are equilibria, they are fixed points of every finite-duration map $\Phi_\sigma$. EqFM can therefore also sample by iterating a single jump, $x^{(k)}=\Phi_\sigma(x^{(k-1)})$ for a fixed $\sigma$, without a schedule or the terminal map, stopping each sample once it stops changing. Taking $\sigma=0.2$, this reaches FID $1.99$ with $19.7$ NFE on average (Appendix~\ref{app:fixed-point}). \Cref{tab:broader-comparison} compares these results with autonomous and drifting models on ImageNet-256, separating training setups and counting guidance evaluations in NFE.

\begin{table}[t]
\centering
\small
\setlength{\tabcolsep}{4pt}
\renewcommand{\arraystretch}{1.12}
\begin{tabular*}{\linewidth}{@{\extracolsep{\fill}}lll@{}}
\toprule
Method & Training & FID $\downarrow$ (NFE) \\
\midrule
Drifting, latent-L/2~\citep{deng2026drifting} & Direct & 1.54 (1) \\
BTM map~\citep{lee2026beckmann} & Direct map & 17.58 (1), 17.04 (2)\apadd{, 16.53 (5)} \\
BTM field~\citep{lee2026beckmann} & Field & 1.87 (500) \\
EqM~\citep{wang2025equilibrium} & Field & 68.19 (8), 1.90 (500) \\
\midrule
iMF-XL/2~\citep{geng2025improved} & Direct & 1.72 (1), 1.54 (2) \\
$\alpha$-Flow-XL/2+~\citep{zhang2025alphaflow} & Direct & 2.58 (1), 2.15 (2) \\
IMM-XL/2~\citep{zhou2025imm} & Direct & 8.05 (2), 1.99 (16) \\
FreeFlow-XL/2, SiT teacher~\citep{tong2025datafree} & Distillation & 1.69 (1) \\
$\pi$-Flow, flow matching teacher~\citep{chen2025piflow} & Distillation & 3.34 (1) \\
\midrule
\textbf{EqFM (ours)} & Field-init. SD & 2.90 (1), 2.28 (2), 1.96 (8), 1.87 (64) \\
\textbf{EqFM, tuned sampler} & Field-init. SD & 2.90 (1), 1.85 (2), 1.67 (8), 1.57 (64) \\
\apadd{\textbf{EqFM, no guidance}} & \apadd{Field-init. SD} & \apadd{9.79 (1), \ADD{6.80 (2)}, 5.34 (5)} \\
\bottomrule
\end{tabular*}
\caption{\textbf{Comparison with autonomous, drifting, and few-step models on class-conditional ImageNet-256.}
FID-50k in latent space, with NFE in parentheses. Baseline values are published results;
the 8-NFE EqM value is our evaluation. NFE includes CFG evaluations. \apadd{The BTM map and EqFM without guidance use no guidance.} Direct denotes
no separately pretrained generative teacher as a loss target; SD denotes self-distillation.
EqFM uses field initialization, and Drifting uses pretrained features. Distillation uses a pretrained teacher. For the few-step baselines, we exclude variants trained with REPA or learned perceptual features; IMM uses guidance weight $1.5$, so its 8 guided steps count as 16 NFE. Training budgets,
architectures, and evaluation implementations vary. EqFM sampler settings are given in
\cref{tab:imagenet-tuned}.}
\label{tab:imagenet-flow-map}
\label{tab:broader-comparison}
\end{table}

\paragraph{Classifier-free guidance.}
We evaluate classifier-free guidance rules on the pretrained autonomous field
(250 Euler steps) on ImageNet-256 at several weights.
Although at $\omega=1.5$, which gives the lowest FID, the three rules perform similarly, naive CFG degrades while norm matching and perpendicular guidance retain lower FID (Table~\ref{tab:cfg-imagenet}) and coherent samples (Figure~\ref{fig:cfg-imagenet-examples}) at higher CFG scales, which are often preferred by humans \citep{nichol2022glide}.


\section{Conclusion}
\label{sec:discussion}

In this work, we introduced equilibrium flow maps, a method for amortizing the generative dynamics of autonomous flow-based generative models, such as those trained via Equilibrium Matching.
We showed that the autonomous flow map depends only on a single time, the duration of advancement.
Because autonomous flows converge only in infinite time, we showed how to compactify this duration, making it practical to learn the map over a finite interval.
On ImageNet-256, a single EqFM model improves from FID $2.90$ at 1 NFE to $1.96$ at 8 NFE and continues to improve with additional steps, and on CIFAR-10 it outperforms architecture- and step-matched two-time flow maps.
\FloatBarrier

\bibliography{paper}
\bibliographystyle{iclr2027_conference_unsrt}
\newpage
\appendix

\section{Background on stochastic interpolants and flow maps}
\label{app:background}

We recall the usual formulation of stochastic interpolants and the flow maps associated with time-dependent velocity fields~\citep{albergo2023stochastic,boffi2024flowmap,boffi2025consistency}. These results provide the finite-time counterparts of the autonomous flow and compactified flow map introduced in Section~\ref{sec:fields}.

\subsection{Stochastic interpolants and probability flows}
\label{app:finite-interpolants}
\label{app:background-interpolants}

Let $x_0\sim\rho_0$ and $x_1\sim\rho_1$ be independent. A stochastic
interpolant~\citep{albergo2023stochastic,albergo2023building} takes the form
\begin{equation}
I_t=\alpha_t x_0+\beta_t x_1,\qquad t\in[0,1],
\label{eq:app-general-interpolant}
\end{equation}
where $\alpha,\beta$ are differentiable and satisfy
$\alpha_0=\beta_1=1$ and $\alpha_1=\beta_0=0$.
Its marginals $\rho_t=\law(I_t)$ interpolate between the source and target,
and the corresponding conditional velocity is
\begin{equation}
b_t(x)=\E[\dot I_t\mid I_t=x].
\label{eq:app-general-velocity}
\end{equation}
This velocity verifies $\partial_t\rho_t+\nabla\cdot(\rho_t b_t)=0$ in the weak
sense. Consequently, when the associated ODE
$\dot x_t=b_t(x_t)$ is well posed, its solution initialized from
$\rho_0$ has law $\rho_t$ at time $t$. The stochastic interpolant
therefore has the same distribution as the deterministic
probability flow, even though individual interpolant paths need not
coincide with ODE trajectories.

We use the linear interpolant throughout the paper:
\begin{equation}
I_t:=(1-t)x_0+t x_1,
\qquad
b_t(x)=\E[x_1-x_0\mid I_t=x].
\label{eq:bounded_linear_interpolant}
\end{equation}

In contrast, the infinite-horizon interpolant of
\eqref{eq:infinite-interpolant} follows the same line segment with
$t=r_\tau$ and uses the unbounded autonomous time $\tau\ge0$.

\subsection{Flow maps}
\label{app:finite-flow-maps}
\label{app:background-flowmaps}

For the velocity field $b_t$, let $X_{s,t}(x)$ be the solution at time $t$
of $\dot x_u=b_u(x_u)$ that starts from $x$ at time $s$.
Thus $X_{s,s}=\mathrm{Id}$ and, under the probability-flow property above,
$(X_{0,1})_\#\rho_0=\rho_1$.
Rather than resolving the ODE numerically over many small steps,
flow map methods approximate this solution operator directly.
Assuming sufficient regularity and well-posedness, it satisfies
\begin{align}
\partial_t X_{s,t}(x)&=b_t(X_{s,t}(x)),
\label{eq:app-finite-lagrangian}\\
\partial_s X_{s,t}(x)&=-\nabla_x X_{s,t}(x)b_s(x),
\label{eq:app-finite-eulerian}\\
X_{s,t}&=X_{u,t}\circ X_{s,u},\qquad s\le u\le t.
\label{eq:app-finite-semigroup}
\end{align}
The first two equations are the Lagrangian and Eulerian identities;
the last states that consecutive flow map evaluations compose.
The Lagrangian identity also yields
\begin{equation}
\lim_{t\downarrow s}\partial_t X_{s,t}(x)=b_s(x),
\label{eq:app-finite-tangent}
\end{equation}
so the derivative of a vanishing jump recovers the local velocity.

The sign in the Eulerian identity deserves attention: it
measures the change in $X_{s,t}$ when the \emph{starting time} $s$s
varies while $t$ remains fixed. For an autonomous field, the flow map
instead depends only on the \emph{elapsed duration} $t-s$.
Differentiating with respect to that duration gives the positive-sign
Eulerian identity of Theorem~\ref{thm:compactified-characterizations}.
Compactifying the duration changes its derivative by the clock-speed
factor $c(\sigma)$, but does not change the underlying trajectories.

\subsection{Relation to Beckmann Transport Models}
\label{app:relation-btm}
Beckmann Transport Models (BTM)~\citep{lee2026beckmann} learn the terminal map of an autonomous flow directly, by enforcing a stationarity condition along the field. In our framework, the semigroup property implies that the terminal map
is constant along trajectories. Indeed, for any $x$ for which
$\Phi_1(x) = \lim_{\tau\to\infty} X_\tau(x)$ exists and for every $s \geq 0$,
\[
    \Phi_1(X_s(x))
    = \lim_{\tau\to\infty} X_\tau(X_s(x))
    = \lim_{\tau\to\infty} X_{\tau+s}(x)
    = \Phi_1(x).
\]
At any such $x$ where $\Phi_1$ is differentiable, differentiating this
identity with respect to $s$ at $s=0$ gives 
\begin{equation}
    \nabla_x\Phi_1(x)b(x)=0,
    \label{eq:btm-boundary}
\end{equation}
which is exactly the BTM condition.

\subsection{Relation to Drifting Models}
\label{sec:relation-drifting}
Drifting Models~\citep{deng2026drifting} learn a generator using a field that attracts
generated samples toward data and repels them from one another. An analogy with autonomous transport can be drawn through source--sink equations.
Beckmann Transport Models~\citep{lee2026beckmann} establish this structure for autonomous
flow matching and derive a weighted-Poisson formulation if the field is constrained
to be conservative. In our infinite-horizon formulation, the AFM current $j=\mu b$ satisfies
\begin{equation}
  -\nabla\cdot j=\rho_1-\rho_0,
  \label{eq:afm-source-sink-drifting}
\end{equation}
where $\mu$ is the occupation density defined in \cref{app:population_transport}.
For $b=\nabla\phi$, this gives
\begin{equation}
  -\nabla\cdot(\mu\nabla\phi)=\rho_1-\rho_0.
  \label{eq:afm-weighted-poisson}
\end{equation}

Building on this source--sink viewpoint, we can draw an analogy with a
generator-dependent kernel field by replacing the fixed prior with the current
generated distribution $q_\theta=(f_\theta)_\#\rho_0$.
If $K$ is a Green's function of $-\Delta$, then
\[
  \psi_\theta=K*(\rho_1-q_\theta),
  \qquad V_K=\nabla\psi_\theta
\]
satisfies
\begin{equation}
  -\Delta\psi_\theta=\rho_1-q_\theta.
  \label{eq:drifting-poisson}
\end{equation}
The source--sink and Poisson constructions follow the framework of
\citet{lee2026beckmann}; replacing the source with $q_\theta$ provides the analogy
considered here. This special-kernel construction does not characterize the
normalized attraction--repulsion field used by \citet{deng2026drifting}.

However, the equilibrium notions  differ fundamentally. In Drifting, equilibrium
is distributional and obtained across training iterations: the field vanishes when
the generated distribution matches the data distribution. In EqFM, equilibrium
concerns an individual sample's inference trajectory under a fixed autonomous field.

\section{Proofs}
\label{app:proofs}
\label{app:supporting}

We prove the infinite-time transport theorem in
Appendix~\ref{app:population_transport} and the compactified flow map
identities and learning guarantees in the following subsections.
The first result uses assumptions on the source, target, and clock;
the flow map identities rely only on regularity of the autonomous ODE.

\begin{assumption}[Source and target]
\label{ass:source-target}
\label{ass:afm-transport}
The source is $\rho_0=\mathcal N(0,I_d)$ and the target is
$\rho_1=p_1\,d\mathrm{vol}_{\mathcal M}$, where
$\mathcal M\subset\R^d$ is a compact embedded $C^3$ manifold without
boundary of dimension $k$, with $d-k\ge2$, and
$p_1\in C^1(\mathcal M)$ is strictly positive.
\end{assumption}

\begin{assumption}[Clock]
\label{ass:clock}
\label{ass:clock-transport}
The clock of Definition~\ref{def:clock} has finite energy,
\begin{equation}
\int_0^\infty\dot r_\tau^2\,d\tau<\infty,
\label{eq:finite_clock_energy}
\end{equation}
and there exist constants $C>0$ and $m\ge0$ such that
$\dot r_\tau\ge C^{-1}(1-r_\tau)^m$ for every $\tau\ge0$.
\end{assumption}

\begin{assumption}[Well-posed autonomous flow]
\label{ass:flow}
\label{ass:flow-regularity}
\label{ass:compact-flow}
On an open set $\Omega\subseteq\R^d$, the field satisfies
$b\in C^1(\Omega;\R^d)$ and its flow is forward complete in $\Omega$:
for every $x\in\Omega$, the solution of
\eqref{eq:autonomous-ode} exists in $\Omega$ at all finite times.
\end{assumption}

The first assumption provides the geometry needed for the
reference transport result of \citet{lee2026beckmann}.
The clock assumption ensures finite regression energy and enough
control of the occupation density near the target manifold.
The final assumption concerns the ODE: in particular, for the transport
theorem it prevents the AFM trajectory from reaching $\mathcal M$ in
finite autonomous time.

\subsection{Proof of Theorem~\ref{thm:endpoint}}
\label{app:population_transport}
\label{app:regression}

\begin{transportrestatement}[Infinite-time transport]
Under Assumptions~\ref{ass:source-target}, \ref{ass:clock}, and~\ref{ass:flow},
with $\Omega=\R^d\setminus\mathcal M$, the autonomous flow~\eqref{eq:autonomous-ode}
converges almost surely as $\tau\to\infty$ to a limit
$x_\infty\in\mathcal M$ with $x_\infty\sim\rho_1$.
\end{transportrestatement}

The AFM objective fixes a time-independent field, but unlike
ordinary flow matching it does not prescribe the time-dependent
marginals of its flow. To establish terminal transport, we compare
this field with a reference autonomous field whose transport to
$\rho_1$ is known. The two fields will differ only by a positive
change in speed along the same trajectories.

\paragraph{A reference field from the bounded-time interpolant.}
\label{app:current-background}
For the linear interpolant $I_t=(1-t)x_0+t x_1$ of
Appendix~\ref{app:finite-interpolants}, let $\rho_t=\law(I_t)$ and
$b_t(x)=\E[x_1-x_0\mid I_t=x]$.
For every smooth compactly supported $\varphi$,
\begin{equation}
\frac{d}{dt}\E[\varphi(I_t)]
=\E[\nabla\varphi(I_t)\cdot\dot I_t]
=\E[\nabla\varphi(I_t)\cdot b_t(I_t)].
\label{eq:app-weak-interpolant}
\end{equation}
Consequently, $\rho_t$ satisfies
\begin{equation}
\partial_t\rho_t+\nabla\cdot(\rho_t b_t)=0
\label{eq:continuity_appendix}
\end{equation}
in the weak sense. Define
\begin{equation}
\nu(x)=\int_0^1\rho_t(x)\,dt,
\qquad
j(x)=\int_0^1\rho_t(x)b_t(x)\,dt.
\label{eq:reference_current}
\end{equation}
Integrating the continuity equation~\eqref{eq:continuity_appendix} in $t$ gives
\begin{equation}
-\nabla\cdot j=\rho_1-\rho_0
\label{eq:stationary_current}
\end{equation}
in the weak sense. Where $\{\nu>0\}$, define the
reference autonomous field
\begin{equation}
\bar b(x)=\frac{j(x)}{\nu(x)}.
\label{eq:reference_field}
\end{equation}

\begin{proposition}[Reference transport; \citet{lee2026beckmann}]
\label{prop:reference-transport}
Under Assumption~\ref{ass:source-target},
\begin{equation}
\nu>0,\qquad j,\nu,\bar b\in C^1(\R^d\setminus\mathcal M).
\label{eq:btm_regularity}
\end{equation}
For $\rho_0$-almost every $x$, the solution of
\begin{equation}
\frac{dY_s}{ds}=\bar b(Y_s),\qquad Y_0=x,
\label{eq:reference_ode}
\end{equation}
remains in $\R^d\setminus\mathcal M$ until a finite time $S(x)>0$
and has an endpoint $\bar T(x)=\lim_{s\uparrow S(x)}Y_s\in\mathcal M$.
Moreover,
\begin{equation}
(\bar T)_\#\rho_0=\rho_1.
\label{eq:btm_pushforward}
\end{equation}
\end{proposition}

\paragraph{The clock and occupation density.}
\label{app:schedules}
We now determine the field selected by the AFM regression.
The clock changes how much weight that regression assigns to each
spatial location, while leaving the integrated current $j$ unchanged.
Set $t=r_\tau$, and define the clock speed in bounded time by
\begin{equation}
c(t):=\dot r_{r^{-1}(t)}, \qquad
\frac{d\tau}{dt}=\frac1{c(t)},\qquad
r^{-1}(t)=\int_0^t\frac{du}{c(u)}.
\label{eq:clock_speed_appendix}
\end{equation}
The infinite-horizon interpolant at autonomous time $\tau$ coincides with
the linear interpolant at $t=r_\tau$, so
\begin{equation}
\rho_\tau(x)=\rho_{r_\tau}(x),\qquad
\E[\dot I_\tau\mid I_\tau=x]
=c(r_\tau)b_{r_\tau}(x).
\label{eq:density_clock_relation}
\end{equation}
Its occupation density is
\begin{equation}
\mu(x):=\int_0^\infty\rho_\tau(x)\,d\tau
=\int_0^1\frac{\rho_t(x)}{c(t)}\,dt.
\label{eq:occupation}
\end{equation}
With the same substitution the AFM objective becomes
\begin{align}
\mathcal L_{\mathrm{AFM}}(\hat b)
&=\int_0^\infty\E\big[\|\hat b(I_\tau)-\dot I_\tau\|^2\big]d\tau\notag\\
&=\int_0^1\E\big[\|\hat b(I_t)-c(t)(x_1-x_0)\|^2\big]\frac{dt}{c(t)}.
\label{eq:afm_compactified}
\end{align}
Notice that the change-of-variables weight $1/c(t)$ follows from
infinite-time regression; it is not an implementation regularizer.
The integrated conditional current is independent of the clock:
\begin{align}
\int_0^\infty\rho_\tau(x)\E[\dot I_\tau\mid I_\tau=x]d\tau
&=\int_0^\infty\rho_{r_\tau}(x)\dot r_\tau b_{r_\tau}(x)d\tau\notag\\
&=\int_0^1\rho_t(x)b_t(x)dt=j(x).
\label{eq:afm_current_equals_j}
\end{align}
Finally, $\int_0^\infty \dot r_\tau^2d\tau=\int_0^1c(t)dt$.

\begin{lemma}[Occupation density]
\label{lem:occupation-density}
\label{lem:occupation}
Under Assumptions~\ref{ass:source-target} and~\ref{ass:clock},
\begin{equation}
0<\mu(x)<\infty\quad(x\notin\mathcal M),
\qquad \mu\in C^1(\R^d\setminus\mathcal M).
\label{eq:mu_positive_finite}
\end{equation}
\end{lemma}
\begin{proof}
Conditioned on $x_1$, the Gaussian source gives
$I_\tau\mid x_1\sim\mathcal N(r_\tau x_1,(1-r_\tau)^2I_d)$.
Its density is strictly positive for finite $\tau$, so $\mu>0$.
For finiteness, fix $x\notin\mathcal M$ and put
$\delta=\operatorname{dist}(x,\mathcal M)>0$ and
$R=\max_{y\in\mathcal M}\|y\|$. With $s_t=1-t$,
\begin{equation}
\rho_t(x)=\E_{x_1}\!\left[(2\pi s_t^2)^{-d/2}
\exp\!\left(-\frac{\|x-tx_1\|^2}{2s_t^2}\right)\right].
\label{eq:occupation-gaussian-density}
\end{equation}
Choose $s_*=\delta/[2(R+\delta)]$ and $t_*=1-s_*$.
For $t\le t_*$, the density obeys
$\rho_t(x)\le(2\pi)^{-d/2}s_*^{-d}$, while
$\int_0^{t_*}dt/c(t)=r^{-1}(t_*)<\infty$.
For $t\ge t_*$ and $x_1\in\mathcal M$,
$\|x-tx_1\|\ge\delta-s_tR\ge\delta/2$.
Thus
$\rho_t(x)\le(2\pi)^{-d/2}s_t^{-d}
\exp[-\delta^2/(8s_t^2)]$.
By Assumption~\ref{ass:clock},
$1/c(t)\le C s_t^{-m}$, and
$s^{-d-m}\exp[-\delta^2/(8s^2)]$ is bounded near $s=0$.
The integral defining $\mu(x)$ is therefore finite.

For regularity, fix the ball $B(x,\delta/2)$. The same Gaussian
bounds hold uniformly for points in this ball, with $\delta$
replaced by $\delta/2$. Differentiating the density gives
\[
\nabla_y\rho_t(y)=-\E_{x_1}\!\left[
\frac{y-tx_1}{s_t^2}(2\pi s_t^2)^{-d/2}
\exp\!\left(-\frac{\|y-tx_1\|^2}{2s_t^2}\right)
\right].
\]
Since $\|y-tx_1\|\le \|x\|+\delta+R$ on that ball,
these derivatives satisfy integrable bounds of the same form,
with an additional factor $s_t^{-2}$.
Dominated differentiation under
$\mu(y)=\int_0^1\rho_t(y)dt/c(t)$ gives
$\mu\in C^1(B(x,\delta/2))$.
\end{proof}

\begin{lemma}[Population AFM field]
\label{lem:population_afm}
Under Assumptions~\ref{ass:source-target} and~\ref{ass:clock}, the ideal infinite-horizon AFM
objective has a unique minimizer in $L^2(\mu)$, up to
$\mu(x)\,dx$-almost-everywhere equality, given on $\Omega=\R^d\setminus\mathcal M$ by
\begin{equation}
b(x):=\frac{j(x)}{\mu(x)},\qquad x\in\Omega.
\label{eq:population_field}
\end{equation}
\end{lemma}

\begin{proof}
Because
$\dot I_\tau = \dot r_\tau(x_1-x_0),$
its total target energy is
\begin{align}
A
&:=
\int_0^\infty
\mathbb E\|\dot I_\tau\|^2\,d\tau
\nonumber\\
&=
\mathbb E\|x_1-x_0\|^2
\int_0^\infty\dot r_\tau^2\,d\tau
<\infty.
\label{eq:target_energy}
\end{align}
The first factor is finite because $x_0$ is Gaussian and $x_1$ is
supported on the compact set $\mathcal M$; the second is finite by
\eqref{eq:finite_clock_energy}.

The integrated conditional current is $j$ by~\eqref{eq:afm_current_equals_j}.
We next check that $b$ belongs to the natural regression space
$L^2(\mu)$. For fixed $x$, the Cauchy--Schwarz inequality gives
\begin{align}
\|j(x)\|^2
&=
\left\|
\int_0^\infty
\rho_\tau(x)
\mathbb E[\dot I_\tau\mid I_\tau=x]
\,d\tau
\right\|^2
\nonumber\\
&\le
\left(
\int_0^\infty\rho_\tau(x)\,d\tau
\right)
\left(
\int_0^\infty
\rho_\tau(x)
\left\|
\mathbb E[\dot I_\tau\mid I_\tau=x]
\right\|^2d\tau
\right)
\nonumber\\
&=
\mu(x)
\int_0^\infty
\rho_\tau(x)
\left\|
\mathbb E[\dot I_\tau\mid I_\tau=x]
\right\|^2d\tau.
\end{align}
The conditional Jensen inequality gives
\[
\left\| \mathbb E[\dot I_\tau\mid I_\tau=x] \right\|^2 \le \mathbb E[ \|\dot I_\tau\|^2 \mid I_\tau=x].
\]
Therefore
\begin{align}
\int_{\mathbb R^d}
\frac{\|j(x)\|^2}{\mu(x)}\,dx
&\le
\int_0^\infty
\int_{\mathbb R^d}
\rho_\tau(x)
\mathbb E[
\|\dot I_\tau\|^2
\mid I_\tau=x]
\,dx\,d\tau
\nonumber\\
&=
\int_0^\infty
\mathbb E\|\dot I_\tau\|^2\,d\tau
\nonumber\\
&=
A
<
\infty.
\label{eq:field_energy}
\end{align}
Since $b=j/\mu$,
\[
\int_{\mathbb R^d} \mu(x)\|b(x)\|^2\,dx = \int_{\mathbb R^d} \frac{\|j(x)\|^2}{\mu(x)}\,dx <\infty.
\]

Now let $\hat b\in L^2(\mu)$. The cross term is integrable because
\begin{align}
&
\int_0^\infty
\mathbb E
\left[
|\hat b(I_\tau)\cdot\dot I_\tau|
\right]d\tau
\nonumber\\
&\qquad\le
\left(
\int_{\mathbb R^d}
\mu(x)\|\hat b(x)\|^2\,dx
\right)^{1/2}
A^{1/2}
<
\infty.
\end{align}
Conditioning on $I_\tau=x$ and using
\eqref{eq:afm_current_equals_j},
\begin{align}
\int_0^\infty
\mathbb E[
\hat b(I_\tau)\cdot\dot I_\tau]
\,d\tau
&=
\int_{\mathbb R^d}
\hat b(x)\cdot j(x)\,dx
\nonumber\\
&=
\int_{\mathbb R^d}
\mu(x)\hat b(x)\cdot b(x)\,dx.
\end{align}
Similarly,
\[
\int_0^\infty \mathbb E\|\hat b(I_\tau)\|^2\,d\tau = \int_{\mathbb R^d} \mu(x)\|\hat b(x)\|^2\,dx.
\]
Expanding the regression objective therefore gives
\begin{align}
\mathcal L_{\mathrm{AFM}}(\hat b)
&=
A
+
\int
\mu(x)\|\hat b(x)\|^2\,dx
-
2\int
\mu(x)\hat b(x)\cdot b(x)\,dx
\nonumber\\
&=
\mathcal L_{\mathrm{AFM}}(b)
+
\int_{\mathbb R^d}
\mu(x)\|\hat b(x)-b(x)\|^2\,dx.
\label{eq:population_pythagorean}
\end{align}
Hence $b=j/\mu$ is the unique minimizer in $L^2(\mu)$, up to
$\mu(x)\,dx$-almost-everywhere equality.
\end{proof}

The current $j$ fixes the direction of both fields,
while their respective densities $\nu$ and $\mu$ determine the speed
along that direction. In particular, $b=(\nu/\mu)\bar b$, and the
positivity of the multiplier lets us transfer the reference endpoint
statement to the AFM flow.

\begin{lemma}[Positive time reparameterization]
\label{lem:positive_time_reparameterization}
Let $\Omega\subset\mathbb R^d$ be open,
$f\in C^1(\Omega;\mathbb R^d)$, and
$a\in C^1(\Omega;(0,\infty))$. Set
$g=af.$
Suppose
$\frac{dY_s}{ds}=f(Y_s), \qquad Y_0=x,$
is defined on $[0,S)$ and
$Y_s\to p\in\partial\Omega \qquad \text{as }s\uparrow S.$
Then the $g$-trajectory from $x$ follows the same oriented curve and
has the same endpoint $p$, possibly under a different time
parametrization.
\end{lemma}

\begin{proof}
Define
$\tau(s) := \int_0^s\frac{du}{a(Y_u)}.$
Since $a(Y_u)>0$, $\tau(s)$ is strictly increasing. Let
$\tau^\star:=\lim_{s\uparrow S}\tau(s)\in(0,\infty]$
and let $s=\eta(\tau)$ denote the inverse map from $[0,\tau^\star)$ to $[0,S)$.
Differentiating
$\tau(\eta(\tau))=\tau$
gives
$\eta'(\tau) = a(Y_{\eta(\tau)}).$
Define
$X_\tau:=Y_{\eta(\tau)}.$
Then
\begin{align}
\frac{dX_\tau}{d\tau}
&=
\left.
\frac{dY_s}{ds}
\right|_{s=\eta(\tau)}
\eta'(\tau)
\nonumber\\
&=
f(Y_{\eta(\tau)})
a(Y_{\eta(\tau)})
\nonumber\\
&=
g(X_\tau).
\end{align}
Thus $X$ is a $g$-trajectory from the same initial point. Since
$g\in C^1$, the ODE is locally unique, so this is the $g$-trajectory
from $x$.

Because $\eta$ is increasing and maps $[0,\tau^\star)$ onto $[0,S)$,
$X$ and $Y$ visit exactly the same points in the same order. Finally,
$\eta(\tau)\uparrow S \qquad \text{as }\tau\uparrow \tau^\star,$
and therefore
\[
\lim_{\tau\uparrow \tau^\star}X_\tau = \lim_{\tau\uparrow \tau^\star}Y_{\eta(\tau)} = \lim_{s\uparrow S}Y_s = p.
\]
\end{proof}

\begin{proof}[Proof of Theorem~\ref{thm:endpoint}]
Equations~\eqref{eq:reference_field} and
\eqref{eq:population_field} give
\begin{equation}
b(x)
=
\frac{\nu(x)}{\mu(x)}
\bar b(x).
\label{eq:positive_rescaling}
\end{equation}
Set
\begin{equation}
a(x):=\frac{\nu(x)}{\mu(x)}.
\label{eq:a_definition}
\end{equation}
By Lemma~\ref{lem:occupation-density} and~\eqref{eq:btm_regularity},
\begin{equation}
a\in
C^1(
\mathbb R^d\setminus\mathcal M;(0,\infty)).
\label{eq:a_regular}
\end{equation}

Fix $x$ outside the $\rho_0$-null exceptional set of
Proposition~\ref{prop:reference-transport}. The reference trajectory
satisfies
\[
Y_s\longrightarrow \bar T(x)\in\mathcal M
\quad\text{as }s\uparrow S(x).
\]
On $\Omega=\R^d\setminus\mathcal M$, the relation
$b=a\bar b$, with $a>0$ and $a\in C^1(\Omega)$, allows us to apply
Lemma~\ref{lem:positive_time_reparameterization}. Thus the AFM trajectory
follows the same oriented curve and has the same terminal point $T(x)$.
By~\eqref{eq:btm_pushforward},
\begin{equation}
T_\#\rho_0=(\bar T)_\#\rho_0=\rho_1.
\label{eq:afm_pushforward}
\end{equation}

It remains to show that this endpoint is reached at infinite, rather than
finite, autonomous time. For the same initial point, the time
reparameterization in Lemma~\ref{lem:positive_time_reparameterization}
has terminal time
\[
\tau^\star = \int_0^{S(x)} \frac{ds}{a(Y_s)} = \int_0^{S(x)} \frac{\mu(Y_s)}{\nu(Y_s)}\,ds.
\]
If $\tau^\star<\infty$, the AFM trajectory would approach
$\mathcal M$ at the finite time $\tau^\star$, contradicting forward completeness
in $\Omega$ (Assumption~\ref{ass:flow}). Hence
$\tau^\star=\infty.$
Consequently,
\begin{equation}
\lim_{\tau\to\infty}X_\tau(x)
=
T(x)\in\mathcal M
\quad
\text{for }\rho_0\text{-almost every }x,
\qquad
T_\#\rho_0=\rho_1.
\label{eq:infinite_time_transport_appendix}
\end{equation}
\end{proof}

\subsection{Proof of Theorem~\ref{thm:compactified-characterizations}}
\label{app:proof-characterizations}
\label{app:finite_maps}

The transport proof used the particular field obtained by AFM. The
flow map identities, by contrast, are consequences of autonomy and ODE
regularity, regardless of how the field was learned.
The statement below holds on any open set where the autonomous flow is
forward complete.

\thmcharacterizations*

\begin{proof}
By Assumption~\ref{ass:flow}, the autonomous ODE has a locally
unique flow, jointly $C^1$ in elapsed time and initial condition. ODE
uniqueness and autonomy give
\begin{equation}
X_{\tau+s}(x)=X_s(X_\tau(x))=X_\tau(X_s(x)).
\label{eq:flow_semigroup_appendix}
\end{equation}
The defining ODE is
\begin{equation}
\partial_\tau X_\tau(x)=b(X_\tau(x)).
\label{eq:flow_lagrangian_appendix}
\end{equation}
Differentiating the second composition in~\eqref{eq:flow_semigroup_appendix}
with respect to $s$ at $s=0$ yields
\begin{equation}
\partial_\tau X_\tau(x)=\nabla_x X_\tau(x)b(x).
\label{eq:flow_eulerian_appendix}
\end{equation}
Since $\Phi_\sigma=X_{r^{-1}(\sigma)}$ and
$\frac{d}{d\sigma}r^{-1}(\sigma)=1/c(\sigma)$,
the chain rule in~\eqref{eq:flow_lagrangian_appendix} and
\eqref{eq:flow_eulerian_appendix} gives the Lagrangian and Eulerian
conditions:
\begin{align}
c(\sigma)\partial_\sigma\Phi_\sigma(x)
&=b(\Phi_\sigma(x)),
\label{eq:compact_lagrangian_appendix}\\
c(\sigma)\partial_\sigma\Phi_\sigma(x)
&=\nabla_x\Phi_\sigma(x)b(x).
\label{eq:compact_eulerian_appendix}
\end{align}
Finally, the autonomous semigroup gives
\begin{equation}
\Phi_{r_{\tau_1+\tau_2}}
=X_{\tau_1+\tau_2}
=X_{\tau_2}\circ X_{\tau_1}
=\Phi_{r_{\tau_2}}\circ\Phi_{r_{\tau_1}}.
\label{eq:compact_semigroup_appendix}
\end{equation}
\end{proof}

\subsection{Proof of Corollary~\ref{cor:tangent}}
\label{app:proof-tangent}

The behavior of the map at zero duration follows directly from
the Lagrangian identity. It identifies the field recovered by the
map's parametrization $\Phi_\sigma(x)=x+\sigma v_\sigma(x)$, and is
used in the origin loss of Section~\ref{sec:method}.

\cortangent*

\begin{proof}
Evaluating the Lagrangian condition~\eqref{eq:lagrangian} at $\sigma=0$
gives
\[
c(0)\left.\partial_\sigma\Phi_\sigma(x)\right|_{\sigma=0}
=b(\Phi_0(x)).
\]
By Definition~\ref{def:clock}, $r_0=0$ and $\dot r_0=1$, so $r^{-1}(0)=0$ and
$c(0)=\dot r_{r^{-1}(0)}=\dot r_0=1$. Moreover, by~\eqref{eq:compactified-map}
and~\eqref{eq:equilibrium-flow}, $\Phi_0(x)=X_{r^{-1}(0)}(x)=X_0(x)=x$. Therefore
$\lim_{\sigma\to0}\partial_\sigma\Phi_\sigma(x)=b(x)$ by continuity of $\partial_\sigma\Phi$.
If $\Phi_\sigma(x)=x+\sigma v_\sigma(x)$ and $v_\sigma(x)$ is continuous
at $\sigma=0$, then for $\sigma>0$,
\[
v_\sigma(x)=\frac{\Phi_\sigma(x)-\Phi_0(x)}{\sigma}.
\]
Taking $\sigma\downarrow0$ gives
$v_0(x)=\lim_{\sigma\to0}\partial_\sigma \Phi_\sigma(x)=b(x)$.
\end{proof}

\subsection{Uniqueness of the flow map characterizations}
\label{app:proof-uniqueness}

The identities of Theorem~\ref{thm:compactified-characterizations}
are necessary properties of the exact flow. For learning, they must also
identify that flow among candidate maps. The following proposition shows
that each identity, together with the identity map and the correct
tangent at zero duration, is sufficient.

\begin{proposition}[Uniqueness]
\label{prop:uniqueness}
\label{prop:flow-map-uniqueness}
Let $b$ satisfy Assumption~\ref{ass:flow} on an open set $\Omega$, and let
$Y:[0,1)\times\Omega\to\Omega$ be jointly $C^1$ and satisfy
\[
Y_0(x)=x,\qquad
\lim_{\sigma\to0}\partial_\sigma Y_\sigma(x)=b(x).
\]
If $Y$ satisfies any one of the following conditions,
\begin{align}
c(\sigma)\partial_\sigma Y_\sigma(x)
&=b(Y_\sigma(x)), \label{eq:Y-lagrangian}\\
c(\sigma)\partial_\sigma Y_\sigma(x)
&=\nabla_xY_\sigma(x)b(x), \label{eq:Y-eulerian}\\
Y_{r_{\tau_1+\tau_2}}
&=Y_{r_{\tau_2}}\circ Y_{r_{\tau_1}}, \label{eq:Y-semigroup}
\end{align}
then $Y_\sigma=\Phi_\sigma$ for all $\sigma\in[0,1)$.
\end{proposition}

\begin{proof}
Define $F_\tau(x):=Y_{r_\tau}(x)$. Since $r_0=0$, we have
$F_0(x)=Y_0(x)=x$.

If $Y$ satisfies the Lagrangian condition~\eqref{eq:Y-lagrangian}, then
\begin{align*}
\partial_\tau F_\tau(x)
&=\dot r_\tau\left.\partial_\sigma Y_\sigma(x)\right|_{\sigma=r_\tau}\\
&=c(r_\tau)\partial_\sigma Y_{r_\tau}(x)
=b(Y_{r_\tau}(x))=b(F_\tau(x)).
\end{align*}
Thus $F_\tau$ solves the same autonomous ODE as $X_\tau$ with the same
initial condition, so ODE uniqueness gives $F_\tau=X_\tau$.

If $Y$ satisfies the Eulerian condition~\eqref{eq:Y-eulerian}, then
$\partial_\tau F_\tau(x)=\nabla_xF_\tau(x)b(x)$.
Fix $T\ge0$ and $x\in\Omega$, and set $z_s:=X_{T-s}(x)$ for $0\le s\le T$.
Then $\dot z_s=-b(z_s)$, and hence
\begin{align*}
\frac{d}{ds}F_s(z_s)
&=\partial_sF_s(z_s)+\nabla_xF_s(z_s)\dot z_s\\
&=\nabla_xF_s(z_s)b(z_s)-\nabla_xF_s(z_s)b(z_s)=0.
\end{align*}
Evaluating this constant at $s=0$ and $s=T$ yields
$F_T(x)=F_0(X_T(x))=X_T(x)$.

Finally, if $Y$ satisfies the semigroup condition~\eqref{eq:Y-semigroup},
then $F_{\tau+h}=F_h\circ F_\tau$. Differentiating in $h$ at zero gives
\[
\partial_\tau F_\tau(x)
=\left.\partial_hF_h(y)\right|_{h=0,\,y=F_\tau(x)}.
\]
Because $F_h(y)=Y_{r_h}(y)$, the clock satisfies $\dot r_0=1$, and the
assumed tangent condition gives
$\left.\partial_hF_h(y)\right|_{h=0}
=\dot r_0\lim_{\sigma\to0}\partial_\sigma Y_\sigma(y)=b(y)$.
Thus $\partial_\tau F_\tau(x)=b(F_\tau(x))$; together with $F_0(x)=x$,
ODE uniqueness again yields $F_\tau=X_\tau$.
In every case,
$Y_\sigma=F_{r^{-1}(\sigma)}=X_{r^{-1}(\sigma)}=\Phi_\sigma$.
\end{proof}

\subsection{Proof of Proposition~\ref{prop:self-distillation}}
\label{app:proof-self-distillation}

The origin loss identifies the autonomous field
$\widehat v_0=b$. The interval loss then enforces a flow map identity
at positive durations. Their combination identifies the entire map by
Proposition~\ref{prop:uniqueness}.

\propselfdistillation*

Uniqueness holds up to sets of measure zero among candidates for which $\hat\Phi$ is jointly $C^1$ on $[0,1)\times\Omega$ and $\hat v$ is continuous at $\sigma=0$, where $\Omega=\R^d\setminus\mathcal M$.

\begin{proof}
The population regression identity~\eqref{eq:population_pythagorean}, written in interpolation
time using~\eqref{eq:corrected-loss}, gives
\[
    \mathcal L_{\mathrm{AFM}}(\hat v_0)
    =\mathcal L_{\mathrm{AFM}}(b)
    +\int_{\mathbb R^d}\mu(x)\norm{\hat v_0(x)-b(x)}^2\,dx.
\]
Consequently, the origin loss is bounded below by $\mathcal L_{\mathrm{AFM}}(b)$,
with equality precisely when $\hat v_0=b$ almost everywhere with respect to the occupation
measure. The exact flow map attains this bound by~\eqref{eq:tangent-origin}, and its interval loss vanishes since it satisfies the flow-map identities~\eqref{eq:compact_lagrangian_appendix}--\eqref{eq:compact_semigroup_appendix}. It therefore minimizes
the combined objective for every $\alpha>0$.

Conversely, a minimizer must attain the origin lower bound and have zero interval loss.
The Gaussian source gives positive interpolant densities away from the data manifold, and
the sampling densities are positive throughout their stated domains. For the candidates in the proposition, zero interval loss therefore enforces the corresponding
identity in~\eqref{eq:Y-lagrangian}--\eqref{eq:Y-semigroup} on the flow domain. Together with $\hat\Phi_0=\mathrm{Id}$ and $\hat v_0=b$,
Proposition~\ref{prop:uniqueness} yields $\hat\Phi_\sigma=\Phi_\sigma$ for $\sigma<1$.
The parametrization then determines $\hat v_\sigma$ for $\sigma>0$, while the origin
objective determines $\hat v_0$. This proves uniqueness up to sets of measure zero.
\end{proof}

\section{Classifier-free guidance}
\label{app:cfg}

\subsection{High-guidance instability}
\label{app:cfg-time}

Let $b_c(x)=b(x;c)$ and $b_u(x)=b(x;\varnothing)$ denote the conditional and
unconditional autonomous fields, and let
$b_{\mathrm{naive}}^\omega=\omega b_c-(\omega-1)b_u$ be the naive guided field~\eqref{eq:cfg-naive}.
To understand its failure at large $\omega$, at states with $b_c\ne0$ decompose
the unconditional field relative to the conditional field as
\[
b_u=\alpha b_c+b_u^\perp,\qquad
\alpha=\frac{b_u^\top b_c}{\norm{b_c}^2},\qquad
(b_u^\perp)^\top b_c=0.
\]
Then naive CFG becomes
\[
\begin{aligned}
b_{\mathrm{naive}}^\omega
&=\omega b_c-(\omega-1)b_u\\
&=\underbrace{\bigl[1-(\omega-1)(\alpha-1)\bigr]}_{\gamma(x)}b_c
  -(\omega-1)b_u^\perp.
\end{aligned}
\]
Thus guidance has two effects: the orthogonal term steers the trajectory
perpendicular to the conditional direction, while $\gamma(x)$ rescales the conditional autonomous field
itself. Since repeated autonomous evolution relies on $b_c$ to move the state
toward equilibrium, $\gamma<1$ weakens this restoring component and
$\gamma<0$ reverses it.

\subsection{Norm matching and perpendicular guidance}
\label{app:cfg-rules}

\noindent\textbf{Norm-matched guidance.}
We remove the relative scale mismatch before extrapolation by defining
\[
\widetilde b_u=\frac{\norm{b_c}}{\norm{b_u}}b_u,\qquad
b_{\mathrm{norm}}=\omega b_c-(\omega-1)\widetilde b_u.
\]
Writing
\[
\cos\theta=\frac{b_u^\top b_c}{\norm{b_u}\,\norm{b_c}},
\]
the component of the guided field along $b_c$ satisfies, for $\omega\ge1$,
\[
\frac{b_c^\top b_{\mathrm{norm}}}{\norm{b_c}^2}
=\omega-(\omega-1)\cos\theta\ge1.
\]
Norm matching therefore prevents a difference in conditional and
unconditional field magnitudes from reversing the conditional 
component of the field.

\medskip
\noindent\textbf{Perpendicular guidance.}
Alternatively, we discard the parallel part of the unconditional correction
and retain only its orthogonal component,
\[
b_{\mathrm{perp}}=b_c-(\omega-1)b_u^\perp.
\]
By construction,
\[
\frac{b_c^\top b_{\mathrm{perp}}}{\norm{b_c}^2}=1,
\]
so the conditional restoring component is left exactly unchanged. This is
closely related to projected CFG rules used for diffusion models
\citep{apg}.

\section{Implementation details}
\label{app:details}
Tables~\ref{tab:eqfm_field_distillation} and~\ref{tab:cifar_config} give the ImageNet-256 and CIFAR-10
training configuration.
\subsection{Time sampling}
\label{app:training-sampling}
For the origin loss, we sample the interpolant time
$t\sim\operatorname{Unif}[0,1]$ and evaluate the student at the origin
$\sigma=0$\apadd{, with weight $W(t)\propto1/(c(t)+\delta)$,
$\delta=10^{-2}$, normalized to mean one}.
\ADD{This inverse-clock weight applies to the data-regression losses at the origin,
not to the interval loss.}
\apadd{Initial field training instead uses $t\sim\operatorname{Unif}[0,1-\varepsilon]$,
$\varepsilon=10^{-3}$, with weight $\frac{1-\varepsilon}{\log(1/\varepsilon)}\frac{1}{1-t}$,
which is $1/c(t)$ normalized to mean one.} For the Eulerian loss, we reuse the same interpolant
sample and independently draw a compactified duration
$\sigma\sim\operatorname{Unif}[10^{-4},1)$; the corresponding autonomous time
is then determined by the clock,
\ADD{$\tau=r^{-1}(\sigma)$ (equal to $-\log(1-\sigma)$ for the exponential clock)},
rather than sampled separately. For the semigroup loss,
we first sample the total compactified duration $\sigma$ with density
proportional to $\sigma$ on $[0,1)$, then sample
$\sigma'\sim\operatorname{Unif}[0,\sigma]$. \ADD{For any clock, we set}
\[
    \ADD{\sigma_-=r\big(r^{-1}(\sigma)-r^{-1}(\sigma')\big),}
\]
so that $\Phi_\sigma=\Phi_{\sigma_-}\circ\Phi_{\sigma'}$
by~\eqref{eq:semigroup}.
\ADD{Only for the exponential clock $r_\tau=1-e^{-\tau}$ does this reduce to
$\sigma_-=(\sigma-\sigma')/(1-\sigma')$. CIFAR-10 uses the clock below.}

\subsection{Baselines}
The MeanFlow-XL/2 results use the checkpoint released in the AlphaFlow
repository~\citep{zhang2025alphaflow}.

\subsection{Self-distillation}
\label{app:imagenet-implementation}
\ADD{Neither CIFAR-10 nor ImageNet EqFM training evaluates an external teacher.
CIFAR-10 starts from random initialization; ImageNet starts from a pretrained autonomous field.}
\ADD{Initial field training minimizes
$\mathcal L_{\mathrm{AFM}}+\frac{0.5}{d}\E_{x_1\sim\rho_1}\|\hat b(x_1)\|^2$,
where $d$ is the latent dimension.}
Following improved MeanFlow (iMF)~\citep{geng2025improved}, we duplicate the last eight transformer blocks and the
output layer into a field head $b=v_0$ beside the map head $v_\sigma$, and condition the network on the guidance weight
$\omega\sim\log\mathcal{U}[1,4]$. The field head is regressed onto the self-guided target
$\operatorname{sg}[q+U-G^{-1}(q,h;\omega)]$, whose fixed point is the norm-matched guided field; the map head is trained
with the Eulerian loss, using the field head's prediction as the tangent.

\subsection{Guided self-distillation objective}
\label{app:guided-objective}
Guiding each jump at sampling time would double its cost. Following iMF~\citep{geng2025improved}, we instead give the
network the guidance weight $\omega$ as an input and train it by self-distillation to output the norm-matched guided
field~\eqref{eq:cfg-norm} directly, so each jump costs 1 NFE. The inverse $G_\omega^{-1}$ below turns the guided prediction
back into an estimate of the unguided conditional field, and the target replaces that estimate with the training velocity.
We write out the full objective below. The network has two heads that share a trunk: a field head
$\hat b(x;c,\omega)$, which predicts the field at zero duration, and a map head $\hat v_\sigma(x;c,\omega)$, which gives
the flow map $\hat\Phi_\sigma(x;c,\omega)=x+\sigma\hat v_\sigma(x;c,\omega)$. Both take the class label
$c\in\{1,\dots,1000\}$ or the null label $\varnothing$, and the guidance weight $\omega\ge 1$.

\paragraph{Sampling.}
Each example draws $x_0\sim\mathcal N(0,I)$, a data latent $x_1$ with its label $c$, $t\sim\operatorname{Unif}[0,1)$,
$\sigma\sim\operatorname{Unif}[10^{-4},1]$, and $\omega=e^{u\log 4}$ with $u\sim\operatorname{Unif}[0,1]$, so that
$\omega\sim\log\mathcal U[1,4]$. With probability $0.1$ the label is replaced by $\varnothing$. We set $x=I_t=(1-t)x_0+tx_1$
and $U=c(t)(x_1-x_0)$ with $c(t)=1-t$.

\paragraph{Guidance map and its inverse.}
For a conditional field $C$ and an unconditional field $h$, define
\[
    z=\omega C-(\omega-1)\norm{C}\,\frac{h}{\norm{h}},
    \qquad
    G_\omega(C,h)=\norm{C}\,\frac{z}{\norm{z}},
\]
that is, norm-matched guidance~\eqref{eq:cfg-norm}, rescaled to the norm of $C$. The rescaled field keeps the zeros of $C$
and a positive component along it. Given $q=G_\omega(C,h)$, the norm and
direction of $q$ determine $C$ uniquely. With $\hat q=q/\norm{q}$, $\hat h=h/\norm{h}$ and $d=\hat q^\top\hat h$,
\[
    G_\omega^{-1}(q,h)=\frac{\norm{q}}{\omega}\big(\beta\,\hat q+(\omega-1)\,\hat h\big),
    \qquad
    \beta=-(\omega-1)\,d+\sqrt{\omega^2-(\omega-1)^2(1-d^2)}\;\ge 1 .
\]
This follows from writing $C=\norm{C}\,\hat C$ with $\norm{C}=\norm{q}$ and solving
$\omega\hat C=\beta\hat q+(\omega-1)\hat h$ for $\norm{\hat C}=1$. The other root is negative. At $\omega=1$, $G_1^{-1}(q,h)=q$.

\paragraph{Self-guided targets.}
At each step, the field head is evaluated without gradient on the same $x$ and $\omega$ with both labels,
$q=\hat b(x;c,\omega)$ and $h=\hat b(x;\varnothing,\omega)$. The target and the tangent are
\[
    S=\begin{cases}U+q-G_\omega^{-1}(q,h) & \text{conditional example,}\\ U & \text{null example,}\end{cases}
    \qquad
    g=\begin{cases}q & \text{conditional example,}\\ h & \text{null example.}\end{cases}
\]
Both are treated as constants (stop-gradient). During the first 5k steps, $S$ is replaced by $(1-\lambda)g+\lambda S$, with
$\lambda$ increasing linearly from $0$ to $1$.

\paragraph{Losses.}
With $\ell$ the per-example mean squared error, the three terms are
\begin{align*}
    \mathcal L_{\mathrm{field}}&=\E\,\ADD{W(t)}\,\ell\big(\hat b(x;c,\omega),\,S\big),\\
    \mathcal L_{\mathrm{map\text{-}origin}}&=\E\,\ADD{W(t)}\,\ell\big(\hat v_0(x;c,\omega),\,S\big),\\
    \mathcal L_{\mathrm{interval}}&=\E\,\ell\big(\hat v_\sigma(x;c,\omega),\,\sg(T)\big),
    \quad
    T=S+\sigma\,\nabla_x\hat v_\sigma(x;c,\omega)\,g+\sigma\,\hat v_\sigma(x;c,\omega)
      -\sigma(1-\sigma)\,\partial_\sigma\hat v_\sigma(x;c,\omega).
\end{align*}
$T$ is the Eulerian target~\eqref{eq:method-target} with clock speed $c(\sigma)=1-\sigma$, with the guided target $S$ in
place of $g$ outside the Jacobian. Both derivative terms are computed with one Jacobian--vector product of the map head
along $(\sigma g,\,-\sigma(1-\sigma))$. Each term is averaged with adaptive weights $1/\operatorname{sg}[\ell+10^{-3}]$, and
the total loss is $2\,\mathcal L_{\mathrm{field}}+\mathcal L_{\mathrm{map\text{-}origin}}+\mathcal L_{\mathrm{interval}}$.
\ADD{The field and map-origin losses use the normalized inverse-clock weight $W(t)$
defined above; the interval loss has no additional inverse-clock weight.}

\paragraph{Fixed point.}
\ADD{For the population squared-error field loss before adaptive reweighting, write
$m_u(x)=\E[W(t)U\mid x]/\E[W(t)\mid x]$ and
$m_c(x)=\E[W(t)U\mid x,c]/\E[W(t)\mid x,c]$.
With $q,h$ held fixed in $S$, the fixed-point relations are $h=m_u$ and
$G_\omega^{-1}(q,h)=m_c$, hence $q=G_\omega(m_c,m_u)$.
The interval loss trains the map along this self-predicted field; no external teacher is evaluated.}

\begin{table}[t]
      \centering
      \small
      \begin{tabular}{lcc}
          \toprule
          Setting & Autonomous field & EqFM (self-distilled) \\
          \midrule
          Model
          & SiT-XL/2, $256^2$
          & SiT-XL/2, $256^2$, separate field head \\
          Parameters
          & 675M
          & 871M (field head: 8 blocks + output layer) \\
          Initialization
          & \apremove{Random} \apadd{SiT-XL/2~\citep{ma2024sit}}
          & Autonomous field (EMA); no teacher evaluations \\
          Trainable parameters
          & Full network
          & Full network \\
          Objective
          & AFM field
          & Eulerian EqFM, self-guided \\
          Active losses
          & $\mathcal L_{\mathrm{AFM}}+\frac{0.5}{d}\E\|\hat b(x_1)\|^2$
          & Field origin, $2$; map origin, $1$; Eulerian, $1$ \\
          Time sampling
          & Uniform-weighted sampler
          & Uniform interpolant and $\sigma$ \\
          $\sigma$ range
          & ---
          & $[10^{-4},\,1]$ \\
          Guidance
          & ---
          & Norm-matched, $\omega\sim\log\mathcal{U}[1,4]$ as input \\
          Label dropout
          & ---
          & $0.1$ \\
          Optimizer
          & AdamW~\citep{loshchilov2019decoupled} $(0.9,\,0.999)$
          & AdamW $(0.9,\,0.95)$ \\
          Weight decay
          & $0$
          & $0$ \\
          Learning rate
          & $1\times10^{-4}$
          & $1\times10^{-4}$ \\
          Learning-rate schedule
          & None
          & Constant (500 warm-up steps) \\
          Global batch size
          & $256$
          & $256$ ($8 \times 32$) \\
          EMA decay $\mu$
          & $0.9999$
          & $0.9999$ \\
          Gradient clipping
          & None
          & $1$ \\
          Precision
          & FP32
          & FP32 (TF32 matrix multiplies) \\
          Training steps
          & 480k
          & 400k \\
          \bottomrule
      \end{tabular}
      \caption{ImageNet-256 training configuration of the autonomous field
      and the self-distilled EqFM model. The field-origin weight was
      $6$ for the first $153$k steps and $2$ afterwards.}
      \label{tab:eqfm_field_distillation}
  \end{table}

\subsection{CIFAR-10}
\label{app:cifar-implementation}
\ADD{The three EqFM runs} use the losses of Section~\ref{sec:method} with the
model's own stopped field, $b=\mathrm{sg}[\hat v_0(I_t)]$, with no external teacher,
and use the same backbone and core training settings.
\paragraph{\ADD{Truncated clock.}}
\ADD{CIFAR-10 uses $c(s)=\min\{1,(1-s)/a\}$ with $a=0.1$, whose inverse clock is
\[
    r^{-1}(s)=
    \begin{cases}
      s, & 0\le s\le1-a,\\
      1-a+a\log\!\dfrac{a}{1-s}, & 1-a<s<1.
    \end{cases}
\]
Thus the clock advances linearly up to $s=0.9$, then approaches $1$
exponentially. Here ``truncated'' means capping the clock speed at $1$,
not cutting off interpolation times; the horizon remains infinite.
The semigroup split uses this clock in the general formula above.}
Table~\ref{tab:cifar_config} lists the interval loss and the other settings that differ between runs. Instead of truncating $t$, the origin loss uses the weight
$1/(c(t)+\delta)$ with $\delta=10^{-2}$, normalized to mean one.
The Eulerian and semigroup losses are divided by their stop-gradient value plus $3.3\times10^{-7}$,
the Lagrangian loss is not, and the total loss is $768\mathcal L_{\mathrm{origin}}+\mathcal L_{\mathrm{interval}}$. All numbers come from one training and one evaluation seed.

\begin{table}[t]
\centering
\small
\setlength{\tabcolsep}{3pt}
\begin{tabular}{llll}
\toprule
Setting & Eulerian & Semigroup & Lagrangian \\
\midrule
Data & \multicolumn{3}{l}{CIFAR-10 train, horizontal flips, unconditional} \\
Network & \multicolumn{3}{l}{EDM2 U-Net, 54.7M parameters, 128 channels, multipliers $(2,2,2)$} \\
 & \multicolumn{3}{l}{4 blocks per level, attention at $16^2$, dropout $0.13$, forced weight norm.} \\
Initialization & \multicolumn{3}{l}{random, no teacher} \\
Clock & \multicolumn{3}{l}{truncated, $c(\sigma)=\min(1,(1-\sigma)/0.1)$} \\
Batch & \multicolumn{3}{l}{512, $75\%$ origin rows ($100\%$ for the first 2k steps), $t\sim\operatorname{Unif}[0,1]$} \\
Durations & uniform on $[10^{-4},1]$ & density $\propto\sigma$, split uniformly & as Eulerian \\
Interval loss & Eulerian & semigroup (no teacher) & Lagrangian \\
Loss normalization & yes & yes & no \\
Optimizer & \multicolumn{3}{l}{AdamW $(0.9,0.999)$, no weight decay, no gradient clipping} \\
Learning rate & \multicolumn{3}{l}{1k warm-up to $4\times10^{-3}$, then $2.8\times10^{-3}$, cosine decay to $10^{-4}$ at 400k} \\
EMA decay & \multicolumn{3}{l}{0.9995, 0.9999, and 0.99997 tracked, with warm-up} \\
Checkpoint & 300k, EMA $0.99997$ & 125k, EMA $0.9999$ & 150k, EMA $0.9999$ \\
Jumps, 1 NFE & \multicolumn{3}{l}{1} \\
Jumps, 2 NFE & 0.35, 1 & \multicolumn{2}{l}{0.5, 1} \\
Jumps, 4 NFE & 0.55, 0.2375, 0.2375, 1 & 0.25, 0.333, 0.5, 1 & 0.2, 0.35, 0.45, 1 \\
Jumps, 8 NFE & 0.55, $6\times0.0792$, 1 & \multicolumn{2}{l}{0.1, 0.1, 0.15, 0.15, 0.167, 0.167, 0.167, 1} \\
Jumps, 16 NFE & 0.55, $14\times0.0339$, 1 & \multicolumn{2}{l}{$4\times0.05$, $4\times0.0875$, $4\times0.075$, $3\times0.05$, 1} \\
\bottomrule
\end{tabular}
\caption{CIFAR-10 configuration. $n\times x$ denotes $n$ jumps of size $x$.}
\label{tab:cifar_config}
\end{table}
\paragraph{\ADD{Improved MeanFlow baseline.}}
\label{app:cifar-imf}
\ADD{We use the official MeanFlow \texttt{cifar10\_v1} architecture and
learning-rate recipe~\citep{geng2025meanflows}, with the iMF
objective~\citep{geng2025improved}. The 55.9M-parameter SongUNet has a
15.6M-parameter auxiliary velocity head, copied from its last eight residual
blocks and output layer and used only during training. We train for 400k
steps at batch size 512, matching EqFM, using Adam and a learning rate
warmed up to $6\times10^{-4}$ over 19,531 steps, then held constant.
Time sampling, augmentation, and adaptive loss weighting follow
iMF~\citep{geng2025improved}.}

\ADD{Sampling uses the uniform grid $t_i=1-i/K$ and
$z\leftarrow z-(t_i-t_{i+1})u_\theta(z,t_{i+1},t_i)$.
We select the checkpoint--EMA pair minimizing mean FID-10k over
$K\in\{1,2,4,8,16\}$, checking snapshots every 12.5k steps from 200k to
400k with EMA decays $0.9999$, $0.99995$, and $0.9996$.
Final FID-50k uses clean-fid's \texttt{legacy\_tensorflow} mode and
CIFAR-10 training-set statistics.}
\FloatBarrier

\section{Additional experiments}
\label{app:exps}

\subsection{Effect of inverse-clock weighting}
\label{app:clock-weighting}
\begin{figure}[H]
\centering
\includegraphics[width=0.8\linewidth]{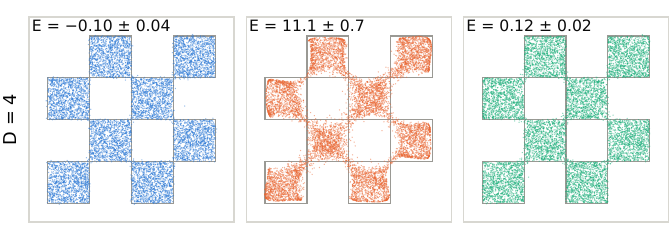}
\caption{\textbf{Effect of inverse-clock weighting.}
Left to right: Flow Matching, uniform-time EqM, and clock-weighted AFM.
The two-dimensional checkerboard is embedded as $Qx\in\R^4$, with
$Q^\top Q=I_2$, and samples are projected back by $Q^\top$.
Annotations report unbiased energy-distance estimates in units of $10^{-4}$,
mean $\pm$ standard deviation over three seeds with 50,000 samples per seed.}
\label{fig:checkerboard}
\end{figure}

We compare uniform-time EqM~\citep{wang2025equilibrium} with clock-weighted
AFM on a checkerboard distribution embedded in $\R^4$. Both use the same
MLP, clock $c(t)=1-t$, and 1,000-step Euler sampler, differing only in the
regression weight $1/c(t)$. Clock weighting substantially reduces the
transport error (\cref{fig:checkerboard}). This comparison isolates the
autonomous field objective; it does not use a learned flow map.

\subsection{High-guidance behavior}
\label{app:high-guidance}
A targeted ImageNet-256 intervention supports the interpretation of Appendix~\ref{app:cfg-time}. At
$\omega=10$, naive guidance gives FID-50k $43.3$. Preventing only reversal,
$\gamma\leftarrow\max(\gamma,0)$, improves FID to $27.0$, whereas
preserving at least the original restoring strength,
$\gamma\leftarrow\max(\gamma,1)$, gives $10.5$,
comparable to norm matching ($10.8$) and perpendicular guidance ($11.9$):
\[
\begin{array}{lccccc}
\toprule
\text{rule} & \text{naive} & \gamma\ge0 & \gamma\ge1
& \text{norm} & \text{perp}\\
\midrule
\text{FID-50k} & 43.3 & 27.0 & 10.5
& 10.8 & 11.9\\
\bottomrule
\end{array}
\]
At the standard $\omega=1.5$, the guidance rules are
essentially indistinguishable, indicating that the stabilization primarily
matters in the high-guidance regime.

\begin{figure}[H]
\centering
\begingroup
\setlength{\unitlength}{\linewidth}
\setlength{\fboxsep}{0pt}
\newcommand{\cfgExampleHeader}[2]{%
  \put(#1,0.4677){\makebox(0,0){\colorbox{white}{%
    \makebox[0.09\linewidth]{\fontsize{7}{8}\selectfont\strut$\omega=#2$}}}}}
\begin{picture}(1,0.52498)
\put(0,0){\includegraphics[width=\linewidth]{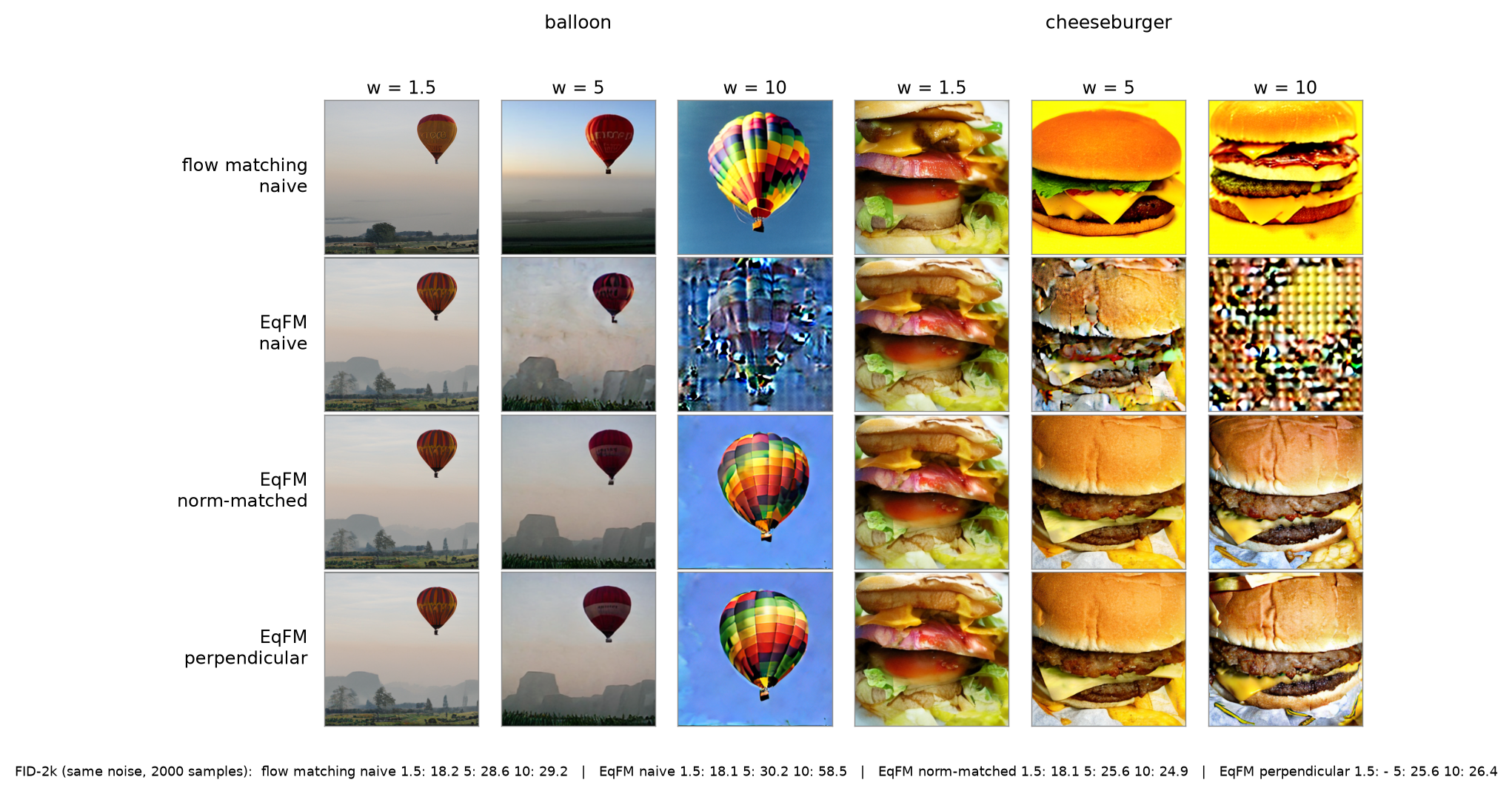}}
\cfgExampleHeader{0.2654}{1.5}
\cfgExampleHeader{0.3825}{5}
\cfgExampleHeader{0.4985}{10}
\cfgExampleHeader{0.6161}{1.5}
\cfgExampleHeader{0.7336}{5}
\cfgExampleHeader{0.8511}{10}
\end{picture}
\endgroup
\caption{\textbf{High-guidance ImageNet-256 examples.} Balloon and
 cheeseburger samples at three guidance strengths, with the same initial
 noise across methods in each column. Naive CFG degrades at $\omega=10$;
 norm matching and perpendicular guidance retain coherent samples.
The FID-2k values shown in the panel use 2,000 samples.}
\label{fig:cfg-imagenet-examples}
\end{figure}

\subsection{Guidance input per NFE}
\label{app:omega-sweep}
Table~\ref{tab:omega-sweep} reports FID-50k with the untuned schedule for each guidance weight $\omega$ and NFE;
\Cref{tab:imagenet-flow-map,fig:imagenet-step-scaling} use the best value in each row.

\begin{table}[h]
\centering
\small
\setlength{\tabcolsep}{4pt}
\begin{tabular}{lccccccccc}
\toprule
NFE & $\omega=1.25$ & $\omega=1.3$ & $\omega=1.35$ & $\omega=1.4$ & $\omega=1.45$ & $\omega=1.5$ & $\omega=1.6$ & $\omega=1.75$ & $\omega=1.9$ \\
\midrule
1 & -- & -- & -- & -- & -- & 3.46 & 3.10 & \textbf{2.90} & 3.03 \\
2 & -- & -- & -- & 2.42 & -- & \textbf{2.28} & 2.36 & -- & -- \\
3 & -- & -- & -- & 2.18 & \textbf{2.17} & 2.20 & -- & -- & -- \\
4 & -- & 2.28 & -- & \textbf{2.07} & -- & 2.18 & -- & -- & -- \\
8 & -- & -- & 1.99 & \textbf{1.96} & 2.02 & 2.14 & -- & -- & -- \\
16 & 2.21 & -- & \textbf{1.92} & \textbf{1.92} & 1.98 & 2.10 & -- & -- & -- \\
32 & 2.10 & -- & \textbf{1.88} & 1.89 & 1.96 & 2.11 & -- & -- & -- \\
64 & 2.07 & 1.93 & \textbf{1.87} & 1.89 & -- & 2.14 & -- & -- & -- \\
128 & 2.07 & 1.93 & \textbf{1.88} & 1.91 & -- & 2.17 & -- & -- & -- \\
\bottomrule
\end{tabular}
\caption{ImageNet-256 FID-50k by NFE and guidance weight $\omega$, with the untuned schedule. Bold: best in each row.}
\label{tab:omega-sweep}
\end{table}

\subsection{Tuned sampling schedules}
\label{app:tuned-schedules}
Section~\ref{sec:experiments} uses the jump sizes $\sigma_k=1/(K-k+1)$, which split the noise
level into equal steps and work well for any NFE. At 8 NFE, tuning the jump sizes reduces FID
from $1.96$ to $1.81$ with guidance held constant across jumps. Letting guidance vary between jumps
reduces it further to $1.67$ (Table~\ref{tab:tuned-fid}). We
found these schedules by sweeping FID on 10k samples, an efficient way to improve a trained
checkpoint with limited compute. For 16, 32, and 64 NFE, each of the first seven jumps of the
tuned 8-NFE schedule is split into equal jumps that compose to it under the exponential clock
(Table~\ref{tab:tuned-64}).

\begin{table}[h]
\centering
\small
\begin{tabular}{lcc}
\toprule
NFE & Fixed guidance & Guidance per jump \\
\midrule
1 & 2.83 & -- \\
2 & 2.15 & 1.85 \\
4 & 1.90 & 1.76 \\
8 & 1.81 & 1.67 \\
16 & 1.80 & 1.63 \\
32 & 1.79 & 1.62 \\
64 & 1.73 & 1.57 \\
\bottomrule
\end{tabular}
\caption{ImageNet-256 FID-50k with tuned schedules.}
\label{tab:tuned-fid}
\end{table}

\begin{table}[h]
\centering
\small
\begin{tabular}{lc*{8}{c}}
\toprule
NFE & $\omega$ & \multicolumn{8}{c}{Jump sizes} \\
\midrule
1 & 1.81 & 1 \\
2 & 1.52 & 0.48 & 1 \\
4 & 1.56 & 0.26 & 0.26 & 0.31 & 1 \\
8 & 1.43 & 0.12 & 0.13 & 0.16 & 0.12 & 0.13 & 0.09 & 0.23 & 1 \\
\bottomrule
\end{tabular}
\caption{Tuned schedules with a fixed guidance scale.}
\label{tab:tuned-one-omega}
\end{table}

\begin{table}[h]
\centering
\small
\begin{tabular}{ll*{8}{c}}
\toprule
NFE & & \multicolumn{8}{c}{Jumps} \\
\midrule
2 & Size & 0.44 & 1 \\
  & $\omega$ & 1.03 & 3.51 \\
\addlinespace
4 & Size & 0.27 & 0.27 & 0.35 & 1 \\
  & $\omega$ & 1.10 & 1.66 & 1.77 & 2.11 \\
\addlinespace
8 & Size & 0.10 & 0.16 & 0.14 & 0.08 & 0.10 & 0.19 & 0.24 & 1 \\
  & $\omega$ & 1.00 & 1.00 & 1.42 & 1.39 & 1.60 & 1.87 & 2.11 & 2.40 \\
\bottomrule
\end{tabular}
\caption{Tuned schedules with a guidance scale per jump.}
\label{tab:tuned-per-jump}
\end{table}

\begin{table}[h]
\centering
\small
\begin{tabular}{lll}
\toprule
Fixed guidance ($\omega=1.43$) & \multicolumn{2}{l}{Guidance per jump} \\
Jumps & Jumps & $\omega$ \\
\midrule
$15\times0.0082$ & $8\times0.0131$ & 1.00 \\
$13\times0.0107$ & $10\times0.0173$ & 1.00 \\
$11\times0.0155$ & $9\times0.0161$ & 1.42 \\
$9\times0.0146$ & $7\times0.0114$ & 1.39 \\
$7\times0.0192$ & $8\times0.0129$ & 1.60 \\
$5\times0.0197$ & $10\times0.0204$ & 1.87 \\
$3\times0.0843$ & $11\times0.0245$ & 2.11 \\
1 & 1 & 2.40 \\
\bottomrule
\end{tabular}
\caption{Tuned schedules for 64 NFE, in order; $n\times x$ denotes $n$ jumps of size $x$.}
\label{tab:tuned-64}
\end{table}

\begingroup
\subsection{Fixed-point sampling}
\label{app:fixed-point}
By the semigroup condition~\eqref{eq:semigroup}, repeating one jump keeps advancing the sample along the same autonomous trajectory toward equilibrium. We therefore start from $x^{(0)}\sim\mathcal N(0,I)$ and repeat one jump of length $\sigma=0.2$,
\[
    x^{(k)}=\Phi_{0.2}(x^{(k-1)}),
\]
either for a fixed number of calls or, per image, until $\mathrm{RMS}(x^{(k)}-x^{(k-1)})<\delta$ (at most 28 calls). \Cref{tab:fixed-point} uses guidance input $\omega=1.4$ and the same noises and labels in every row. Stopping per image matches or improves on a fixed budget with the same mean NFE and reaches $1.99$. At $\delta=0.003$, images stop after 18, 20, and 21 calls at the 10th, 50th, and 90th percentiles, and none reaches the cap.

\begin{table}[h]
\centering
\small
\begin{tabular}{lrr}
\toprule
Stopping rule & NFE & FID-50k $\downarrow$ \\
\midrule
Fixed number of calls & 14 & 2.23 \\
$\mathrm{RMS}(x^{(k)}-x^{(k-1)})<0.01$ & 14.3 (mean) & 2.19 \\
\midrule
Fixed number of calls & 20 & 1.99 \\
$\mathrm{RMS}(x^{(k)}-x^{(k-1)})<0.003$ & 19.7 (mean) & 1.99 \\
\bottomrule
\end{tabular}
\caption{Fixed-point sampling on ImageNet-256 with $x^{(k)}=\Phi_{0.2}(x^{(k-1)})$.}
\label{tab:fixed-point}
\end{table}
\endgroup

\subsection{Interval losses on CIFAR-10}
\label{app:cifar-losses}
Table~\ref{tab:cifar-losses} compares the interval losses on CIFAR-10, with the rest of the recipe fixed (Table~\ref{tab:cifar_config}). The semigroup and Lagrangian losses are markedly worse than the Eulerian loss at 1 NFE ($22.91$ and $220.39$ against $4.83$) and remain behind with more NFE.

\begin{table}[h]
\centering
\small
\begin{tabular}{lrrrrr}
\toprule
$K$ & 1 & 2 & 4 & 8 & 16 \\
\midrule
Eulerian   & \textbf{4.83} & \textbf{4.15} & \textbf{3.01} & \textbf{2.96} & \textbf{2.93} \\
Semigroup & 22.91 & 13.22 & 10.43 & 7.32 & 6.03 \\
Lagrangian & 220.39 & 62.53 & 32.46 & 9.48 & 5.74 \\
\bottomrule
\end{tabular}
\caption{\textbf{CIFAR-10 interval losses.} FID-50k at $K$ NFE for EqFM trained from scratch with each interval loss.}
\label{tab:cifar-losses}
\end{table}

\subsection{\texorpdfstring{Robustness to perturbations}{Robustness to perturbations}}
\label{app:robustness}
\begin{figure}[H]
\centering
\subcaptionbox{EqFM\label{fig:perturb-eqfm}}[0.36\linewidth]{\includegraphics[width=\linewidth]{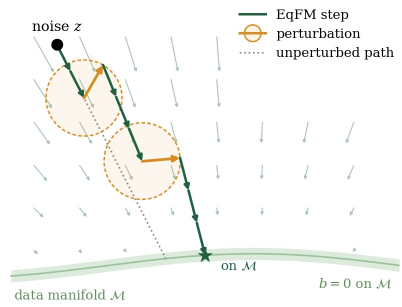}}\hspace{0.03\linewidth}
\subcaptionbox{MeanFlow\label{fig:perturb-meanflow}}[0.36\linewidth]{\includegraphics[width=\linewidth]{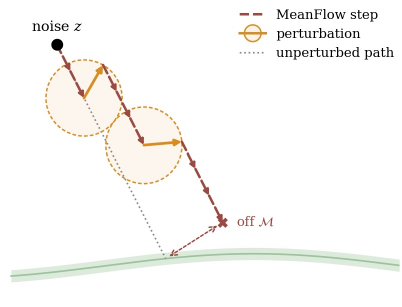}}\\[-0.7ex]
\subcaptionbox{FID-50k\label{fig:perturb-fid}}[0.36\linewidth]{\includegraphics[width=\linewidth]{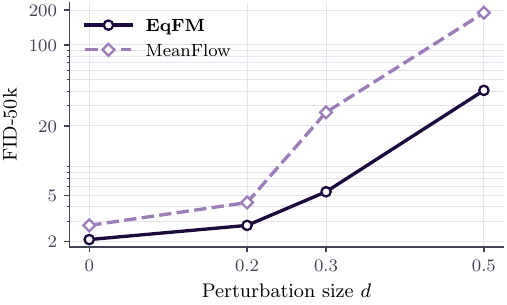}}\hspace{0.03\linewidth}
\subcaptionbox{Top-1 accuracy\label{fig:perturb-accuracy}}[0.36\linewidth]{\includegraphics[width=\linewidth]{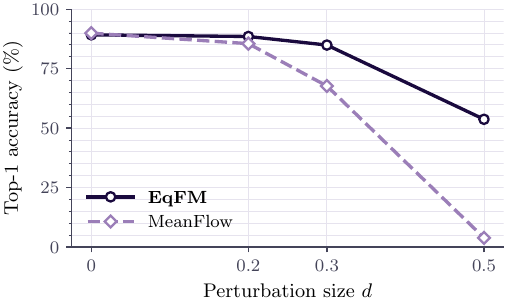}}
\caption{\textbf{Robustness to perturbations during ImageNet-256 sampling.}
(a,b)~Schematic responses to unannounced perturbations; two are drawn, while
the experiment applies three. (c,d)~FID-50k (log scale) and ResNet-50~\citep{he2016deep} top-1
accuracy as perturbation size $d$ increases.}
\label{fig:perturb}
\end{figure}

Before evaluations $K/4$, $K/2$, and $3K/4$ of the $K=8$-NFE sampler, we replace
$x$ by $x+d\|x\|v$ for a random unit direction $v$, without changing either
sampler's schedule. We pair noises, labels, and perturbation directions across
models. At $d=0.3$, FID rises by $3.31$ for EqFM versus
$23.40$ for MeanFlow; at $d=0.5$, top-1 accuracy is $53.7\%$ versus $3.9\%$
(Figure~\ref{fig:perturb}c,d). This is
consistent with restoring equilibrium dynamics: EqFM advances from its
perturbed state without a time input, whereas MeanFlow uses the nominal time
even after the state leaves its expected path, allowing errors to compound.

\begingroup
\subsection{Estimated time input for MeanFlow}
\label{app:meanflow-time}
MeanFlow takes the scheduled time as input even when the state has drifted from it. To test whether this explains its degradation with NFE (\cref{fig:imagenet-step-scaling}), we train a small network $h$ to read the noise level of a state, minimizing $\E\big(h((1-n)x+n\epsilon)-n\big)^2$ with $n\sim\mathrm{Unif}[0,1]$; its held-out root-mean-square error is $0.0168$. At each step of the released MeanFlow-XL/2 sampler, we then give the network $\hat n=h(x)$ as its time input and jump from $\hat n$ to the next scheduled level. With the same noises and labels, this lowers FID at every NFE, from $2.97$ to $2.67$ at 32 NFE, but FID still rises with NFE and stays above EqFM (\cref{fig:meanflow-time}a).

\Cref{fig:meanflow-time}b shows the gap between the scheduled level $n_k$ and the level $h(x)$ read from the state. Without the correction, the gap grows from about $0.009$ to $0.021$ along sampling; this is of the order of the error of $h$ itself, so it does not separate drift of the states from estimation error. With the correction, the gap stays near $0.002$, which measures consistency with $h$ rather than accuracy.

\begin{figure}[h]
\centering
\includegraphics[width=0.94\linewidth]{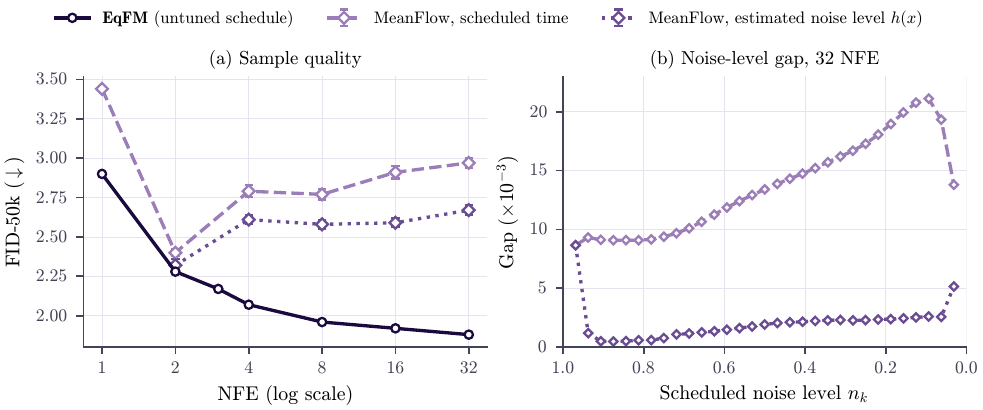}
\caption{\textbf{MeanFlow-XL/2 with the scheduled time or the estimated noise level $h(x)$ as time input.}
(a)~FID-50k on ImageNet-256 with $\pm1$ bootstrap standard deviation; the 1-NFE point comes from an earlier run without error bar. EqFM uses the fixed schedule $\sigma_k=1/(K-k+1)$ of Section~\ref{sec:experiments}.
(b)~Gap $\frac1N\sum_{i=1}^N|h(x^{(i)})-n_k|$ over $N=50{,}000$ samples for the 32-NFE samplers, where $x^{(i)}$ is the state before call $k$ and $n_k=1-k/32$.}
\label{fig:meanflow-time}
\end{figure}
\endgroup

\subsection{Qualitative samples across evaluation budgets}
\label{app:qualitative}

\begin{figure}[t]
\centering
\includegraphics[width=0.96\textwidth]{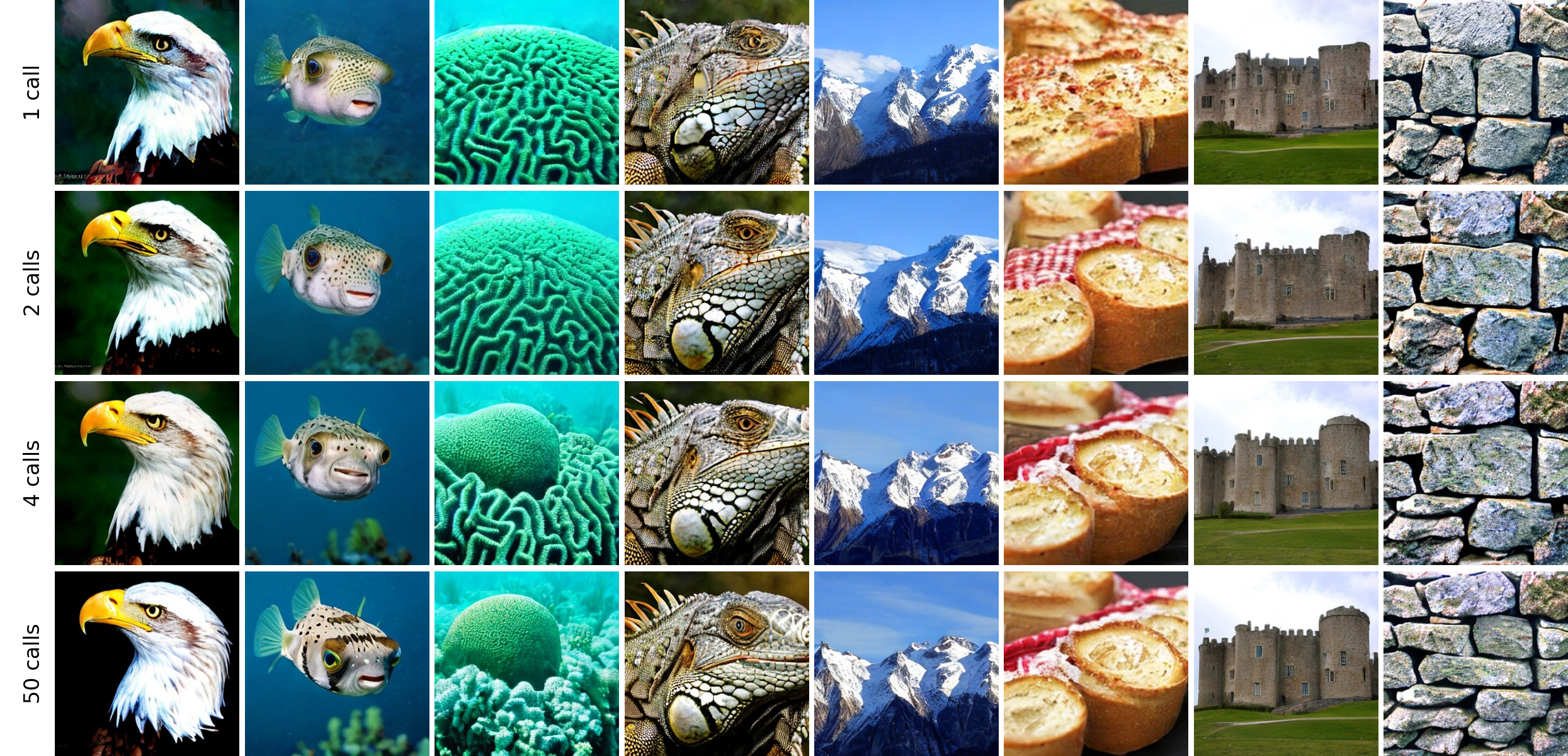}
\caption{\textbf{EqFM samples on ImageNet-256 with 1, 2, 4, and 50 NFE.} Each column uses the same initial noise. The guidance weight is fixed for each NFE and shared by all columns. The examples were selected to show the change with the NFE.}
\label{fig:imagenet-one-vs-eight}
\end{figure}

\end{document}